\documentclass[letterpaper]{article} % DO NOT CHANGE THIS
\usepackage{aaai2027}  % DO NOT CHANGE THIS
\usepackage[hyphens]{url}  % DO NOT CHANGE THIS
\usepackage{graphicx} % DO NOT CHANGE THIS
\usepackage{natbib}  % DO NOT CHANGE THIS AND DO NOT ADD ANY OPTIONS TO IT
\usepackage{caption} % DO NOT CHANGE THIS AND DO NOT ADD ANY OPTIONS TO IT
\usepackage{algorithm}
\usepackage{algorithmic}

\usepackage[table]{xcolor}
\usepackage{multirow}
\usepackage{adjustbox}
\usepackage{amsmath}
\usepackage{tikz}
\usepackage{pifont}
\usepackage{overpic}
\usepackage{cleveref}
\usepackage{amssymb}
\usepackage{bm}
\usepackage{xspace}

\usepackage{newfloat}
\usepackage{listings}
\DeclareCaptionStyle{ruled}{labelfont=normalfont,labelsep=colon,strut=off} % DO NOT CHANGE THIS
\floatstyle{ruled}
\newfloat{listing}{tb}{lst}{}
\floatname{listing}{Listing}

\usepackage{booktabs}

\title{Structured Cross-Modal Bottleneck for Robust Active Speaker Detection}

\author{
    Jisoo Park\equalcontrib,
    Jin Hong\equalcontrib,
    Junseok Kwon\corresponding
}
\affiliations{
    Department of Artificial Intelligence, Chung-Ang University\\
    Seoul, Republic of Korea\\
    \{susiehome, jindl465, jskwon\}@cau.ac.kr
}

\begin{document}

\maketitle

\begin{abstract}
    Active Speaker Detection (ASD) aims to determine if a visible person in a video is speaking by analyzing audio-visual cues. Existing approaches predominantly rely on lip motion as the primary visual feature, leading to a shortcut bias that makes them vulnerable to occlusion, blur, or side-view scenarios. Instead of introducing additional input modalities or increasing model complexity to mitigate this issue, we propose an Information Bottleneck based disentanglement framework that decomposes visual representations into speaker-relevant and speaker-irrelevant components. Our method employs three mutual information objectives specifically designed to align with the multi-modal structure of ASD. Furthermore, a random masking strategy is incorporated to suppress spatially localized shortcut including lips during training. Without requiring additional supervision or input modalities, our method learns robust and generalizable representations. Extensive experiments on AVA-ActiveSpeaker, Columbia, Talkies, WASD, and real-world corruptions show consistent improvements in both standard and occlusion-challenged settings.
\end{abstract}    
\section{Introduction}
\label{sec:intro}

\begin{figure*}[t]
      \centering
    \includegraphics[width=0.95\linewidth]{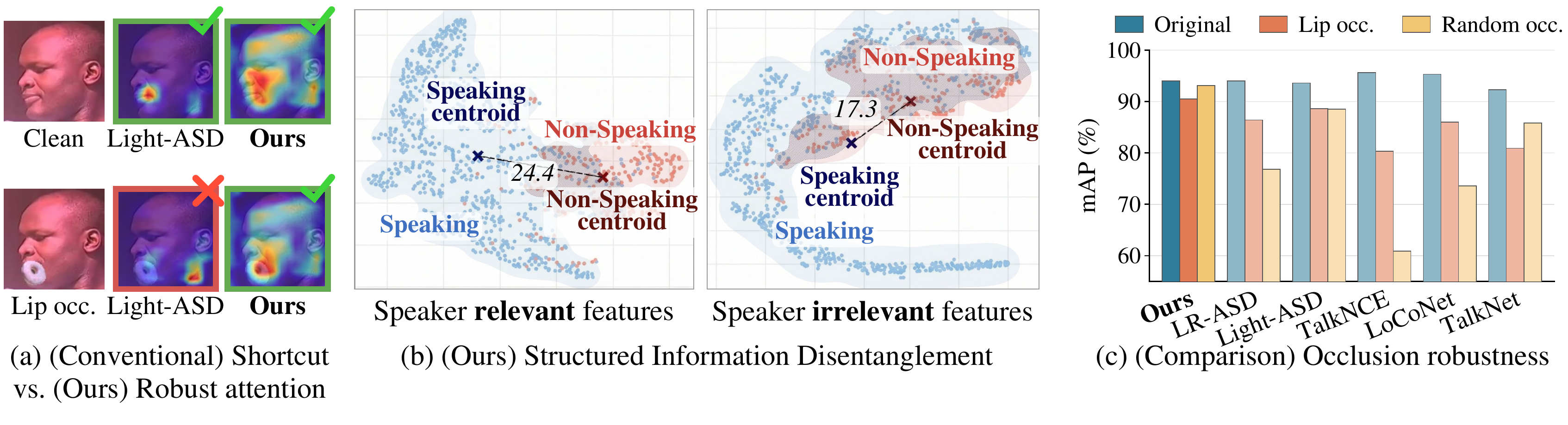}
\caption{\textbf{Rethinking ASD as Structured Cross-Modal Bottleneck.} (a) Conventional ASD models rely on lip-region shortcuts and fail under lip occlusion, whereas our model maintains attention to meaningful facial regions. (b) Our structured cross-modal Information Bottleneck separates speaker-relevant and speaker-irrelevant information through complementary mutual information constraints. (c) The resulting representations improve robustness to both lip-specific and random occlusions.}
  \label{fig:motivation}
\end{figure*}

Active Speaker Detection (ASD) is a fundamental task in audio-visual understanding, with broad applications in video conferencing, media indexing, human-computer interaction, and multimodal learning. It aims to determine whether a visible person in a video is currently speaking by jointly analyzing visual and auditory signals. Recent deep learning methods employing tightly synchronized audio-visual encoders have achieved remarkable performance on standard benchmarks~\cite{roth2020ava, kim2021you, liao2023light, liao2025lr,wang2024loconet}. However, as illustrated in \cref{fig:motivation}(a), existing models suffer from substantial performance degradation when the lip region is occluded or distorted, exposing a critical vulnerability in current ASD systems. Several approaches have attempted to address this fragility by incorporating auxiliary visual cues such as head pose dynamics, facial expressions, or upper-body gestures~\cite{chakravarty2016cross, huang2020improved, roxo2024asdnb, hegde2023gestsync}. Although these strategies can enhance robustness in specific scenarios, they typically require larger spatial crops, higher-resolution inputs, or additional well-aligned modalities, leading to increased model complexity and inference latency. More importantly, these approaches do not fundamentally resolve the issue of lip over-reliance. Instead of improving the robustness of the learned representations, they compensate for fragile visual features by introducing supplementary cues.

We argue that this limitation stems from a shortcut learning bias in the visual encoder. Because lip motion provides the most direct and easily exploitable correlation with the audio stream, conventional audio-visual training objectives encourage the encoder to concentrate speaker-related information predominantly on lip-centric features, neglecting other informative features such as facial dynamics, jaw movement, or pose variation. Thus, this over-reliance yields brittle representations that degrade substantially when the dominant lip cue is occluded, corrupted, or unavailable.

To address this fundamental issue, we propose a novel Information Bottleneck (IB) framework that explicitly factorizes the visual embedding into speaker-relevant and speaker-irrelevant components. Unlike conventional IB formulations~\cite{tishby2000information, alemi2016deep} that apply a generic compression objective to a single latent representation, we introduce a structured cross-modal bottleneck tailored to the intrinsic audio–visual interaction in ASD. Specifically, our formulation decomposes the visual representation and optimizes three complementary mutual information objectives: (1) maximizing the mutual information between the speaker-relevant component and the audio signal to retain audio-correlated visual information, (2) minimizing the mutual information between relevant and irrelevant components to enforce structural disentanglement, and (3) constraining the irrelevant component to be non-predictive of the audio. This structured IB design goes beyond standard compression-based regularization by redistributing information within the visual feature to prevent collapse onto lip-centric cues, encouraging the encoder to retain the minimal yet sufficient set of distributed visual cues required for robust speaker detection. As shown in \cref{fig:motivation}(b), the disentangled representations exhibit a notably larger inter-class separation in the speaker-relevant space (24.4) than in the speaker-irrelevant space (17.3), confirming that discriminative information is concentrated in the relevant component while the irrelevant component remains class-agnostic. To further reinforce this inductive bias, we incorporate a random masking strategy during training that occludes arbitrary facial regions. In contrast to generic data augmentation, the masking operates complementarily with the disentangled bottleneck, reinforcing distributed feature utilization and discouraging spatially localized shortcut reliance.

As our contributions, we make the following advances:
\begin{itemize}
\item~\textit{Structured Cross-Modal Bottleneck for ASD.}
To the best of our knowledge, we present the first IB formulation for ASD. Our framework explicitly factorizes visual features into speaker-relevant and speaker-irrelevant components via a structured multimodal objective. Three complementary mutual information terms suppress lip-centric shortcut learning in audio–visual interaction, while random facial masking encourages distributed feature utilization.

\item~\textit{Robustness without Extra Supervision.} Our disentangled representations yield strong robustness to occlusion, noise, and cross-domain shifts, without requiring auxiliary signals or additional input modalities.

\item~\textit{Compact and Efficient Architecture.} We design a lightweight model with only 1.07M parameters, enabling real-time inference while consistently maintaining strong performance across standard and challenging scenarios.

\item~\textit{Generalizable Representation Learning.}
The modular design of our framework readily extends to downstream audio–visual tasks. We demonstrate effective transfer to talking-head detection, where our disentangled representations adapt with minimal architectural modification.
\end{itemize}

\section{Related Works}
\label{sec:related_works}
\noindent \textbf{Active Speaker Detection.}
Early approaches relied on rule-based audio-visual synchronization or shallow classifiers using handcrafted features~\cite{chakravarty2016active, petridis2017end}. With the advent of deep learning, recent models~\cite{roth2020ava, kim2021you, liao2023light,liao2025lr} use convolutional or recurrent networks to encode visual and audio inputs jointly, showing strong performance on benchmarks like AVA-ActiveSpeaker~\cite{roth2020ava}. Several works have proposed end-to-end frameworks to improve audio-visual signal alignment~\cite{chung2017out, chung2019perfect, alcazar2022end}. UniCon~\cite{zhang2021unicon} enhanced robustness by integrating local and global context via multi-stream processing. ASD-Transformer~\cite{datta2022asd} applied self-attention and cross-modal fusion for efficient speaker detection. SPELL~\cite{min2022learning} modeled long-term audio-visual interactions using spatial-temporal graphs, while ASC~\cite{alcazar2020active} incorporated contextual cues from the scene to resolve speaker ambiguity. EgoNet~\cite{li2025egonet} introduced an egocentric ASD framework that jointly detects speaking activity from both the camera wearer and visible candidates. 

TalkNCE~\cite{jung2024talknce} introduced a talk-aware contrastive loss based on InfoNCE to strengthen frame-level audio-visual alignment during training. More recently, C$^3$ASD~\cite{hong2026c} improved robustness through inter-modality, intra-modality, and prediction-level consistency regularization. While these approaches encourage consistent representations, they do not explicitly disentangle speech-relevant and speech-irrelevant information within the visual representation. Despite these advances, over-reliance on lip motion remains a fundamental challenge in ASD under occlusion, blur, or low-resolution conditions.

\begin{figure*}[t]
    \begin{minipage}[t]{\linewidth}
	\centering
  \includegraphics[width=0.95\linewidth]{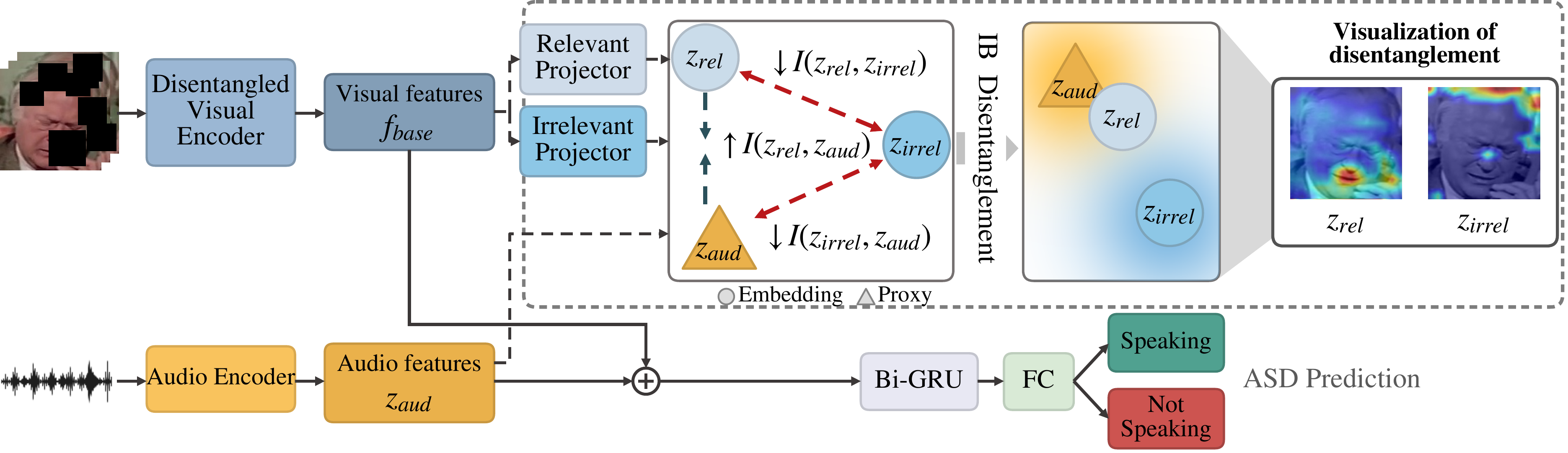}
    \end{minipage}
  \caption{\textbf{Overview of our method.} The visual encoder extracts $f_{\text{base}}$ from randomly masked inputs, which is projected into $z_{\text{rel}}$ and $z_{\text{irrel}}$. Our IB objective aligns $z_{\text{rel}}$ with $z_{\text{aud}}$ ($\uparrow I_1$) while suppressing speaker-irrelevant information ($\downarrow I_2, \downarrow I_3$). \emph{Dashed paths denote training-only regularization} of $f_{\text{base}}$ through the projectors. Only $f_{\text{base}}$ and $z_{\text{aud}}$ are fused for ASD prediction.}
  \label{fig:network}
\end{figure*}

\noindent \textbf{Enhancing Visual Robustness in ASD.}
To overcome the limitations associated with lip dependency, recent studies have proposed augmenting visual inputs with complementary cues such as head movement, facial expression dynamics, or upper-body gestures~\cite{chakravarty2016cross, huang2020improved, roxo2024asdnb, hegde2023gestsync}. However, they typically require larger spatial crops or full-body framing to effectively capture auxiliary signals, leading to increased computational cost. Moreover, they implicitly assume that informative cues are present and clearly visible, rather than addressing the fundamental issue of over-reliance on specific visual features during representation learning.

\noindent \textbf{IB and Disentangled Representation Learning.}
IB theory~\cite{tishby2000information, alemi2016deep} provides a principled framework for learning representations that preserve task-relevant information while discarding unnecessary input details. In visual tasks, IB has been successfully applied to improve generalization and compressibility~\cite{achille2018information}. In multi-modal learning, IB has been leveraged to align or disentangle signals across modalities, as demonstrated by prior works~\cite{tsai2019multimodal, mai2022multimodal}. Practical implementations of IB have advanced significantly with mutual information estimation and minimization techniques (MINE~\cite{belghazi2018mine} and CLUB~\cite{cheng2020club}).

\noindent \textbf{Positioning of Our Work.}
Unlike prior ASD methods focused on cross-modal alignment, consistency regularization, or auxiliary cues, our approach suppresses shortcut bias within a multi-modal Information Bottleneck formulation via complementary mutual information objectives. By redistributing task-relevant information within the visual feature, our method produces minimal yet sufficient visual features that generalize robustly without enlarged spatial context or external supervision.
\section{Proposed Method}
\label{sec:methods}

\Cref{fig:network} illustrates the overall pipeline of our method. 
We decompose the visual embedding into speaker-relevant and speaker-irrelevant components and regulate their interactions through structured mutual information constraints. Guided by the IB principle, our model learns to concentrate task-relevant cross-modal information while suppressing shortcut dependencies on lip motion.
Our framework is built upon three complementary components. 

We first establish a structured factorization of visual representations to isolate speaker-relevant information from nuisance variations (\cref{sec:3.1}). 
We then formulate a structured multi-modal Information Bottleneck that explicitly imposes distinct structural constraints on the multi-modal representations (\cref{sec:3.2}). 
Finally, we introduce a random masking mechanism that reinforces distributed feature utilization and improves robustness to occlusion (\cref{sec:3.3}).

\subsection{Information-Theoretic Disentanglement} \label{sec:3.1}
Given synchronized audio-visual inputs $(x_v, x_a)$, the goal of ASD is to determine whether a visible person is speaking at each video frame. We learn a binary classifier $f(x_v, x_a)$ that predicts speaker activity $Y \in \{0, 1\}$ for each frame. The visual stream is encoded into a shared spatio-temporal feature $f_{\text{base}}$, which is the sole visual representation used for classification. To shape $f_{\text{base}}$ toward robust, distributed cues, we attach two lightweight projection heads that map it into a speaker-relevant embedding $z_{\text{rel}}$, capturing speech-relevant cues (facial motion, pose, context), and a speaker-irrelevant embedding $z_{\text{irrel}}$, absorbing task-irrelevant variations such as identity, lighting, and background. Rather than partitioning $f_{\text{base}}$ or feeding $z_{\text{rel}}$ and $z_{\text{irrel}}$ to the classifier, these projections serve as auxiliary targets for the IB objective: by encouraging $z_{\text{rel}}$ to retain the maximum mutual information with speaker activity while keeping $z_{\text{irrel}}$ disentangled from it and non-predictive, the disentanglement gradients redistribute task-relevant information within $f_{\text{base}}$ itself, steering it away from spatially localized shortcut including lips.

%To improve robustness under occlusion and distractors, we factorize the visual embedding $z$ into two disentangled components: $z_{\text{rel}}$, which captures speech-relevant cues (\eg facial motion, pose, context), and $z_{\text{irrel}}$, which encodes task-irrelevant variations such as identity, lighting, and background. This decomposition is guided by the IB principle, which seeks to preserve task-relevant information in $z_{\text{rel}}$, while discarding confounding or redundant signals into $z_{\text{irrel}}$. \Accordingly, $z_{\text{rel}}$ is encouraged to retain the maximum mutual information with speaker activity, while remaining disentangled from $z_{\text{irrel}}$ and insensitive to irrelevant signals.

\subsection{\mbox{Structured Cross-Modal Bottleneck}}  \label{sec:3.2}
Since speaker activity $Y$ is highly correlated with the audio signals, we use the audio embedding $z_{aud}$ as a proxy for $Y$ during training. As $z_{\text{aud}}$ is jointly supervised by $\mathcal{L}_{\text{cls}}$ on the visible face, it is driven to encode visible-speaker activity rather than raw acoustic content, remaining a valid proxy even under off-screen or overlapping speech. This allows us to bypass the intractability of directly computing mutual information with a discrete label. Under this formulation, a strong alignment between speaker-relevant visual features and the corresponding audio embedding serves as an indicator of speaking activity.
Then, given a batch of representations ($z_{\text{rel}}$, $z_{\text{irrel}}$, $z_{aud}$), we define three contrastive mutual-information estimators, each imposing a distinct structural constraint within our multi-modal Information Bottleneck.
\begin{enumerate}
    \item ${I}_1 = {I}_(z_{\text{rel}}, z_{aud})$, which is maximized to preserve cross-modal consistency by aligning speaker-relevant visual features with the audio signal, thereby capturing speaker activity information.

    \item ${I}_2 = {I}_(z_{\text{irrel}}, z_{aud})$, which is minimized to prevent speaker-related information from being encoded in the irrelevant component.

    \item ${I}_3 = {I}_(z_{\text{rel}}, z_{\text{irrel}})$, which is minimized to enforce structural disentanglement between the relevant and irrelevant subspaces.
\end{enumerate}
Together, these objectives instantiate a structured cross-modal Information Bottleneck that (1) concentrates cross-modal shared information within the speaker-relevant subspace, (2) suppresses cross-modal leakage into the irrelevant component, and (3) enforces disentanglement between the two visual factors. This structured redistribution of information mitigates lip-centric shortcut learning and promotes robust, distributed visual representations.

The resulting disentanglement objective is formulated:
\begin{equation} \label{eq:ib_loss}
{\mathcal{L}}_{\text{disent}} = -{I}_1 + \beta \cdot {I}_2 + \gamma \cdot {I}_3,
\end{equation}
where $\beta$ and $\gamma$ are hyperparameters controlling the regularization strength.
In particular, the negative sign on ${I}_1$ indicates that this term is maximized, whereas ${I}_2$ and ${I}_3$ are minimized. This composite loss guides the model to learn disentangled and robust speaker representations.
The final training objective combines the classification loss with the information-theoretic regularizer in \cref{eq:ib_loss}:
\begin{equation}
\label{eq:loss}
\mathcal{L}_{\text{total}} = \mathcal{L}_{\text{cls}}+\alpha{\mathcal{L}}_{\text{disent}},
\end{equation}
where $\mathcal{L}_{\text{cls}}$ is the binary cross-entropy loss~\cite{tao2021someone} for active speaker classification, and $\alpha$ is the hyperparameter.

\begin{figure}[t]
  \centering
  \includegraphics[width=0.85\linewidth]{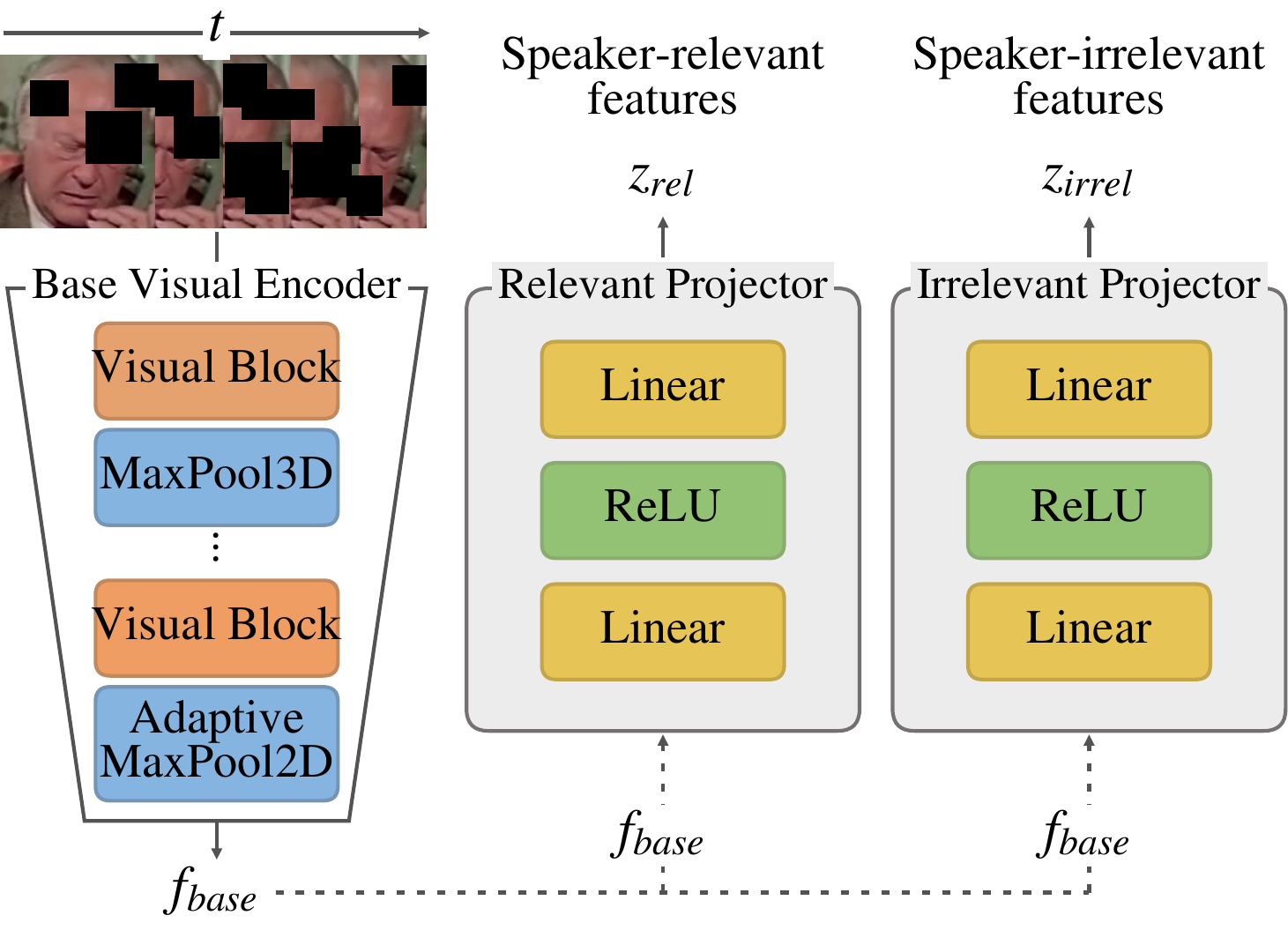}
  \caption{
  \textbf{Disentangled Visual Encoder Architecture.} The base encoder extracts spatio-temporal features $f_{\text{base}}$, which are projected into speaker-relevant and speaker-irrelevant embeddings via separate MLP heads.}
  \label{fig:VFEncoder}
\end{figure}

Since directly computing mutual information in high-dimensional latent spaces is generally intractable, we adopt a contrastive estimation approach to approximate and optimize these objectives in practice.
A contrastive estimation based on InfoNCE~\cite{oord2018representation} provides a scalable approximation of mutual information through discriminative modeling over positive and negative pairs. This enables efficient optimization of our information-theoretic constraints in high-dimensional latent spaces.
For a batch of $N$ samples, the mutual information between representations $u$ and $v$ in \cref{eq:ib_loss} is estimated using  InfoNCE:
\begin{equation}
\begin{aligned}
    I(u,v) &\approx I_{\text{InfoNCE}}(u,v) \\
    &= \mathbb{E}\left[
    \log \frac{\exp(D(u_i,v_i)/\tau)}
    {\sum_{k=1}^{N}\exp(D(u_i,v_k)/\tau)}
    \right],
\end{aligned}
\end{equation}
where $D(\cdot, \cdot)$ is a learned discriminator, $(u_i, v_i)$ is a sampled positive pair, $(u_i, v_k)_{k \neq i}$ are negative pairs sampled from the same batch, and $\tau$ is a temperature scaling parameter. This contrastive formulation encourages high similarity for positive pairs while penalizing incorrect alignments.

\subsection{Mask-based IB Regularization}  \label{sec:3.3}
To mitigate overfitting to superficial visual cues, particularly the mouth region, we introduce a stochastic masking strategy during training. Inspired by masked autoencoding~\cite{geng2022multimodal,he2022masked}, we randomly occlude square patches of varying sizes and positions in the input face frames at each iteration. For temporal consistency, a single mask configuration is applied to all frames within each clip and is resampled only across training iterations. This preserves local facial dynamics for the 3D CNN while preventing reliance on a fixed spatial region. This perturbation encourages the model to exploit complementary and context-aware features across the entire facial region, rather than relying on spatially localized shortcut including lips.
Importantly, the masking mechanism operates complementarily with our IB objective. By suppressing over-represented local features, it regularizes the visual encoder and redistributes attention toward distributed visual cues. Consequently, the speaker-irrelevant component $z_{\text{irrel}}$ captures nuisance variations more effectively, while the speaker-relevant embedding $z_{\text{rel}}$ maintains stronger alignment with the audio representation $z_{\text{aud}}$. This complementary design promotes robust and generalizable representations, improving resilience to occlusion and domain shift in both in-domain and cross-domain settings.

\subsection{Network Architecture}
Our framework comprises a disentangled visual encoder (\cref{fig:VFEncoder}), an audio encoder, and a sequence-level GRU classifier. The visual stream is processed by a lightweight 3D CNN~\cite{liao2023light} that preserves temporal resolution while reducing spatial dimensions, producing a spatio-temporal feature $f_{\text{base}}$. This feature is projected into two subspaces via separate MLP heads, yielding $z_{\text{rel}}$ and $z_{\text{irrel}}$.
The audio stream is encoded from log-mel spectrograms using a convolutional frontend with parallel $(3\times1)/(1\times3)$ and $(5\times1)/(1\times5)$ branches to capture multi-scale temporal patterns.

The audio feature $z_{\text{aud}}$ and the base visual feature $f_{\text{base}}$ are fused via element-wise addition and fed into a bidirectional GRU for temporal modeling and binary classification. Importantly, $z_{\text{rel}}$ and $z_{\text{irrel}}$ are not passed to the classifier; they are produced by two projection heads on top of $f_{\text{base}}$ and are optimized solely through the IB objectives in Eq.~\eqref{eq:ib_loss} as auxiliary regularizers. The disentanglement gradients propagate back through these heads into $f_{\text{base}}$, redistributing its information away from lip-centric shortcuts. In this sense, our disentanglement redistributes information within a single feature $f_{\text{base}}$, which alone (with $z_{\text{aud}}$) drives classification. This redistribution is governed by the structured mutual-information constraints: robustness tracks the structured alignment $I_1 = I(z_{\text{rel}}; z_{\text{aud}})$ rather than regularization strength (\cref{tab:beta_gamma}), and removing either $I_2$ or $I_3$ degrades the effect (\cref{tab:ablation_l2_l3}).

%The audio and visual features ($f_{\text{base}}, z_{\text{rel}}, z_{\text{irrel}}$) are fused via element-wise addition and fed into a bidirectional GRU for temporal modeling and binary classification. A visual-only branch provides auxiliary supervision during training, and all components are optimized end-to-end.
%Feature-level disentanglement is achieved by explicitly separating speaker-relevant and nuisance cues within the visual representation, promoting robust and temporally aligned multimodal learning.
\section{Experiments}
\label{sec:experiments}

\noindent\textbf{Settings.}
We conduct experiments to evaluate the accuracy, robustness, generalization, and transferability of our approach under standard and visually degraded conditions. 

\noindent\textbf{Datasets.}
We train on AVA-ActiveSpeaker~\cite{roth2020ava}, which contains frame-level speaking annotations collected from 262 movies, following the official train, validation, and test splits. For cross-domain evaluation, we use Columbia~\cite{chakravarty2016cross}, Talkies~\cite{alcazar2021maas}, and WASD~\cite{roxo2024wasd}. These datasets contain multi-speaker conversations and unconstrained footage with speaker changes, background noise, and partially occluded faces.

%We train on AVA-ActiveSpeaker~\cite{roth2020ava}, a large-scale benchmark with over 5.3M annotated face tracklets from 262 movies, providing frame-level speaking labels under diverse real-world conditions (\eg occlusion, motion blur, background noise), following the official split (120/33/109 videos for training/validation/testing). For cross-domain evaluation, we use Columbia~\cite{chakravarty2016cross}, an 87-minute five-speaker panel discussion with frequent speaker changes, multiple visible faces, and occlusions, along with two in-the-wild benchmarks: Talkies~\cite{alcazar2021maas}, with interview and podcast clips featuring frequent speaker turns and varied recording conditions, and WASD~\cite{Roxo2024WASD}, with unconstrained scenes such as movies and talk shows containing background noise and partially occluded faces.

\noindent\textbf{Details.}
All models are trained on AVA-ActiveSpeaker and evaluated on the remaining datasets without fine-tuning. Face images are resized to $112\times112$. We train for 30 epochs using Adam with an initial learning rate of 0.001 and a decay factor of 0.05 per epoch. We set $\alpha=0.1$, $\beta=0.5$, and $\gamma=0.1$. We report mAP on AVA, Talkies, and WASD, F1-score on Columbia, and parameters and FLOPs for model complexity.

%All models are trained on the AVA-ActiveSpeaker training set and evaluated on the other datasets without fine-tuning to assess generalization. Face images are resized to $112 \times 112$. Using PyTorch on a single NVIDIA RTX A6000 GPU (48GB), we train for 30 epochs with Adam (initial learning rate 0.001, decayed by 0.05 each epoch). The loss hyperparameters are set to $\alpha = 0.1$ in \cref{eq:loss}, and $\beta = 0.5$, $\gamma = 0.1$ in \cref{eq:ib_loss}. Following standard protocols, we report mAP on AVA-ActiveSpeaker, Talkies, and WASD, and F1-score on Columbia, along with parameters and FLOPs for complexity analysis.

\begin{table}[t]
  \centering
\label{tab:ava_full}
\setlength{\tabcolsep}{7pt}
\renewcommand{\arraystretch}{0.7}
\small
{
\begin{tabular}{lcccc}
\toprule
\textbf{Method} & \textbf{Params(M)} & \textbf{FLOPs(G)} & \textbf{mAP(\%)} \\
\midrule
ASC              & 23.47     & 1.78     & 87.1  \\
MAAS             & 22.51     & 2.82     & 88.8  \\
UniCon           & $>$22.35  & $>$1.81  & 92.2  \\
ASDNet           & 51.34     & 14.88    & 93.5  \\
EASEE-50         & $>$74.66  & $>$65.54 & 94.1  \\
SPELL            & 22.46     & 2.41     & 94.2  \\
SPELL+           & 47.32     & 5.37     & 94.9  \\
LoCoNet          & 34.33     & 4.86     & 95.2 \\
TalkNCE  & 34.33 & 	4.86 & \textbf{95.5} \\
\midrule
\rowcolor{cyan!5} Sync-TalkNet     & 15.74     & 1.53     & 89.8  \\
\rowcolor{cyan!5} TalkNet          & 15.74     & 1.53     & 92.3  \\
\rowcolor{cyan!5} ASD-Trans  & $>$13.91  & $>$1.53  & 93.0  \\
\rowcolor{cyan!5} ADENet           & 33.16     & 22.68    & 93.2  \\
\rowcolor{cyan!5} Light-ASD*       & 1.02 & 0.62 & 94.1(93.6)  \\
\rowcolor{cyan!5} LR-ASD*      & \textbf{0.84} & \textbf{0.51} & 94.5(94.0)  \\
\rowcolor{cyan!5} \textbf{Ours}             & 1.07 & 0.62 & 93.9 \\
\bottomrule
\end{tabular}
}
\caption{\textbf{(In-domain) Comparison of recent ASD methods on the AVA benchmark.} Pretrained and scratch-trained methods are grouped separately. \textit{*Original (reproduced) mAP.}}
\end{table}

\subsection{Comparisons}
%%%%%%%%%%%%%%%%%%%%%%%%%%%%%%%%%%%%%%%%%%%%%%%%%%%%%%%%%%%%%%%%%%%%%%%%%%%%%%%%%%%%%%%%%%%%%%%%%%%

\textbf{In-domain Evaluation.}
We compare our method with recent pretrained and scratch-trained ASD approaches on the AVA-ActiveSpeaker validation set. As shown in \cref{tab:ava_full}, our lightweight model achieves competitive in-domain performance without pretraining. In contrast to methods that improve accuracy through larger backbones or specialized architectures, our method focuses on learning robust visual representations via structured mutual-information constraints.

%We compare our model with recent methods using pretrained weights~\cite{alcazar2020active,alcazar2021maas,zhang2021unicon,kopuklu2021design,alcazar2022end,min2022learning,wang2024loconet}, as well as more closely related approaches trained from scratch~\cite{wuerkaixi2022rethinking,tao2021someone,datta2022asd,xiong2022look,talknce,liao2023light}, on the AVA-ActiveSpeaker validation set. As shown in \cref{tab:ava_full}, our model reaches an mAP of 93.9\%, on par with the best \textit{no-pretraining} method, LR-ASD (94.0\% in our reproduction). Its key advantage, however, is efficiency: while prior methods rely on large backbones (\eg ADENet~\cite{xiong2022look} with 33.2M and ASDNet~\cite{kopuklu2021design} with 51.3M parameters), ours achieves competitive results with only 1.07M. Unlike Light-ASD and LR-ASD, it requires neither architectural specialization nor heavy data augmentation, instead benefiting from regularized, disentangled representations. This shows that principled representation learning via mutual information constraints is a strong alternative to architectural complexity, enabling compact yet robust ASD models.

%%%%%%%%%%%%%%%%%%%%%%%%%%%%%%%%%%%%%%%%%%%%%%%%%%%%%%%%%%%%%%%%%%%%%%%%%%%%%%%%%%%%%%%%%%%%%%%%%%%
\begin{table}[t]
\centering
\label{tab:columbia_original}
\setlength{\tabcolsep}{12pt}
\renewcommand{\arraystretch}{0.7}
\small
{
\begin{tabular}{lccc}
\toprule
\textbf{Model}  & \textbf{Columbia} & \textbf{Talkies} & \textbf{WASD}\\
\midrule
TalkNet & 56.2 & 83.1 & 78.4\\
LoCoNet & 56.5 & 85.3 & 72.9\\
TalkNCE & 55.5 & 88.1 & 61.6\\
Light-ASD & 81.1 & 88.3 & 85.3\\
LR-ASD & 83.1 & 87.6 & 85.2\\
\textbf{Ours} & \textbf{85.1} & \textbf{89.2} & \textbf{85.6}\\
\bottomrule
\end{tabular}
}
\caption{\textbf{(Cross-domain) Comparison on the Columbia, Talkies and WASD dataset without finetuning.}}
\end{table}

% \begin{table}[t]
%     \centering
%     \caption{\textbf{In-the-wild ASD performance on the WASD dataset.} Our method outperforms other models on in-the-wild dataset, showing superior generalization and robustness. All models were trained only on the AVA-ActiveSpeaker.}
%     \label{tab:inthewild_test}
%     \vspace{-2mm}
%     \setlength{\tabcolsep}{30pt}
%     \renewcommand{\arraystretch}{0.7}
%     \small{
%     \begin{tabular}{lc}
%       \toprule
%       \textbf{Model} & \textbf{WASD (mAP)}\\
%       \midrule
%       TalkNet   & 78.4 \\
%       LoCoNet   & 72.9 \\
%       TalkNCE   & 61.6   \\
%       Light-ASD & 85.3 \\
%       LR-ASD    & 85.2 \\
%       \textbf{Ours} & \textbf{85.6} \\
%       \bottomrule
%     \end{tabular}
%     }
% \vspace{-3mm}
% \end{table}

\begin{table*}[t]
\centering
\label{tab:lip_masking}
\setlength{\tabcolsep}{7pt}
\renewcommand{\arraystretch}{0.7}
\small{
\begin{tabular}{lccc|ccc|ccc}
\toprule
\multirow{2}{*}{Model} & \multicolumn{3}{c|}{AVA (mAP)} & \multicolumn{3}{c|}{Columbia (F1 avg)} & \multicolumn{3}{c}{Talkies (mAP)} \\
\cmidrule(lr){2-4} \cmidrule(lr){5-7} \cmidrule(lr){8-10}
& Orig. & COCO lip & Blackbox lip & Orig. & COCO lip & Blackbox lip & Orig. & COCO lip & Blackbox lip \\
\midrule
TalkNet 
& 92.3 
& 88.0 {\scriptsize(4.3$\downarrow$)} 
& 80.9 {\scriptsize(11.4$\downarrow$)} 
& 56.2 
& 27.0 {\scriptsize(29.2$\downarrow$)} 
& 47.8 {\scriptsize(8.4$\downarrow$)} 
& 83.1 
& 79.9 {\scriptsize(3.2$\downarrow$)}
& 78.2 {\scriptsize(4.9$\downarrow$)}\\
LoCoNet 
& \textbf{95.2} 
& 86.7 {\scriptsize(8.5$\downarrow$)} 
& 85.9 {\scriptsize(9.3$\downarrow$)} 
& 67.4 
& 58.0 {\scriptsize(9.4$\downarrow$)} 
& 37.3 {\scriptsize(19.2$\downarrow$)} 
& 85.3 
& 83.5 {\scriptsize(1.8$\downarrow$)}
& 53.5 {\scriptsize(31.8$\downarrow$)} \\
TalkNCE 
& \textbf{95.5} 
& 88.6 {\scriptsize(6.9$\downarrow$)} 
& 80.2{\scriptsize(15.3$\downarrow$)} 
& 67.2
& 58.1 {\scriptsize(9.1$\downarrow$)} 
& 57.6 {\scriptsize(9.6$\downarrow$)} 
& 88.1 
& 86.2 {\scriptsize(1.9$\downarrow$)}
& 65.4 {\scriptsize(22.7$\downarrow$)} \\
Light-ASD 
& 93.6 
& 89.1 {\scriptsize(4.5$\downarrow$)} 
& 88.6 {\scriptsize(5.0$\downarrow$)} 
& 81.1 
& 75.5 {\scriptsize(5.6$\downarrow$)} 
& 80.0 {\scriptsize(1.1$\downarrow$)} 
& 88.3 
& 84.7 {\scriptsize(3.6$\downarrow$)} 
& 85.2{\scriptsize(3.1$\downarrow$)}\\
LR-ASD 
& 94.0 
& 90.2 {\scriptsize(3.8$\downarrow$)} 
& 86.4 {\scriptsize(7.6$\downarrow$)} 
& 83.1 
& 79.9 {\scriptsize(3.2$\downarrow$)} 
& 81.7 {\scriptsize(1.4$\downarrow$)} 
& 87.6 
& 85.3 {\scriptsize(2.3$\downarrow$)} 
& 84.1 {\scriptsize(3.5$\downarrow$)} \\
\textbf{Ours} 
& 93.9
& \textbf{90.7} {\scriptsize(\textbf{3.2$\downarrow$})} 
& \textbf{90.4} {\scriptsize(\textbf{3.5$\downarrow$})} 
& \textbf{85.1} 
& \textbf{82.6} {\scriptsize(\textbf{2.5$\downarrow$})} 
& \textbf{84.0} {\scriptsize(\textbf{1.1$\downarrow$})} 
& \textbf{89.2} 
& \textbf{87.9} {\scriptsize(\textbf{1.3$\downarrow$})}
& \textbf{86.6} {\scriptsize(\textbf{2.6$\downarrow$})}\\
\bottomrule
\end{tabular}
}
\caption{\textbf{Robustness to lip occlusion.}
Parentheses indicate degradation from the original inputs.}
\end{table*}

\begin{table*}[t]
\centering
\label{tab:comp_randommask}
\renewcommand{\arraystretch}{0.7}
\small
\setlength{\tabcolsep}{13pt}
\begin{tabular}{cl|cccccc}
\toprule
Dataset & Cond. & TalkNet & LoCoNet & TalkNCE & Light-ASD & LR-ASD & \textbf{Ours} \\
\midrule
\multirow{4}{*}{AVA}
& C1 & 91.1{\scriptsize($\downarrow$1.2)} & 89.9{\scriptsize($\downarrow$5.3)} & 90.9{\scriptsize($\downarrow$4.6)} & 92.0{\scriptsize($\downarrow$1.6)} & \textbf{93.0}{\scriptsize($\downarrow$1.0)} & \textbf{93.0}{\scriptsize($\downarrow$0.9)} \\
& C2 & 89.9{\scriptsize($\downarrow$2.4)} & 87.5{\scriptsize($\downarrow$7.7)} & 88.8 {\scriptsize($\downarrow$6.7)}& 90.5{\scriptsize($\downarrow$3.1)} & \textbf{91.8}{\scriptsize($\downarrow$2.2)} & \textbf{91.8}{\scriptsize($\downarrow$2.1)} \\
& B1 & 89.6{\scriptsize($\downarrow$2.7)} & 85.1{\scriptsize($\downarrow$10.1)} & 72.3{\scriptsize($\downarrow$23.2)} & 91.0{\scriptsize($\downarrow$2.6)} & 85.9{\scriptsize($\downarrow$8.1)} & \textbf{93.5}{\scriptsize($\downarrow$0.4)} \\
& B2 & 85.8{\scriptsize($\downarrow$6.5)} & 73.5{\scriptsize($\downarrow$21.7)} & 60.8{\scriptsize($\downarrow$34.7)} & 88.5{\scriptsize($\downarrow$5.1)} & 76.8{\scriptsize($\downarrow$17.2)} & \textbf{93.0}{\scriptsize($\downarrow$0.9)} \\
\midrule
\multirow{4}{*}{Columbia}
& C1 & 51.0{\scriptsize($\downarrow$5.2)} & 65.2{\scriptsize($\downarrow$2.2)} & 65.2{\scriptsize($\downarrow$2.3)} & 79.0{\scriptsize($\downarrow$2.1)} & 79.2{\scriptsize($\downarrow$3.9)} & \textbf{83.7}{\scriptsize($\downarrow$1.4)} \\
& C2 & 47.3{\scriptsize($\downarrow$8.9)} & 63.8{\scriptsize($\downarrow$3.6)} & 64.2{\scriptsize($\downarrow$3.3)} & 77.3{\scriptsize($\downarrow$3.8)} & 78.8{\scriptsize($\downarrow$4.3)} & \textbf{82.3}{\scriptsize($\downarrow$2.8)} \\
& B1 & 50.4{\scriptsize($\downarrow$5.8)} & 47.5{\scriptsize($\downarrow$9.0)} & 58.5{\scriptsize($\downarrow$8.7)} & 62.2{\scriptsize($\downarrow$18.9)} & 68.1{\scriptsize($\downarrow$15.0)} & \textbf{73.2}{\scriptsize($\downarrow$11.9)} \\
& B2 & 31.9{\scriptsize($\downarrow$24.3)} & 38.4{\scriptsize($\downarrow$18.1)} & 47.5{\scriptsize($\downarrow$19.7)} & 28.0{\scriptsize($\downarrow$53.1)} & 62.4{\scriptsize($\downarrow$20.7)} & \textbf{63.3}{\scriptsize($\downarrow$21.8)} \\
\midrule
\multirow{4}{*}{Talkies}
& C1 & 82.1{\scriptsize($\downarrow$1.0)} & 83.6{\scriptsize($\downarrow$1.7)} & 87.2{\scriptsize($\downarrow$0.9)} & 86.6{\scriptsize($\downarrow$1.7)} & 86.0{\scriptsize($\downarrow$1.6)} & \textbf{88.4}{\scriptsize($\downarrow$0.8)} \\
& C2 & 81.2{\scriptsize($\downarrow$1.9)} & 82.8{\scriptsize($\downarrow$2.5)} & 86.2{\scriptsize($\downarrow$1.9)} & 84.7{\scriptsize($\downarrow$3.6)} & 85.3{\scriptsize($\downarrow$2.3)} & \textbf{87.6}{\scriptsize($\downarrow$1.6)} \\
& B1 & 58.1{\scriptsize($\downarrow$25.0)} & 47.2{\scriptsize($\downarrow$38.1)} & 55.7{\scriptsize($\downarrow$32.4)} & 74.2{\scriptsize($\downarrow$14.1)} & 74.2{\scriptsize($\downarrow$13.4)} & \textbf{77.1}{\scriptsize($\downarrow$12.1)} \\
& B2 & 54.2{\scriptsize($\downarrow$28.9)} & 45.1{\scriptsize($\downarrow$40.2)} & 51.9{\scriptsize($\downarrow$36.2)} & 65.2{\scriptsize($\downarrow$23.1)} & 64.6{\scriptsize($\downarrow$23.0)} & \textbf{68.5}{\scriptsize($\downarrow$20.7)} \\
\bottomrule
\end{tabular}
\caption{\textbf{Robustness to random occlusion.} C and B denote COCO and black-box patches, respectively; 1 and 2 indicate the number of patches.}
\end{table*}

\noindent\textbf{Cross-domain Evaluation.}
We evaluate all models on Columbia, Talkies, and WASD without fine-tuning. These datasets differ from AVA in scene composition, recording conditions, speaker visibility, and the frequency of overlapping or off-screen speech. As reported in \cref{tab:columbia_original}, our method consistently generalizes well across the three benchmarks, indicating that the learned representations are less dependent on dataset-specific visual patterns. We further observe the same trend on Ego4D~\cite{ego4d} under zero-shot transfer from AVA, achieving 46.82 mAP compared with 42.78 mAP for Light-ASD under the same protocol.

\begin{figure}[t]
    \centering
    \includegraphics[width=0.9\linewidth]{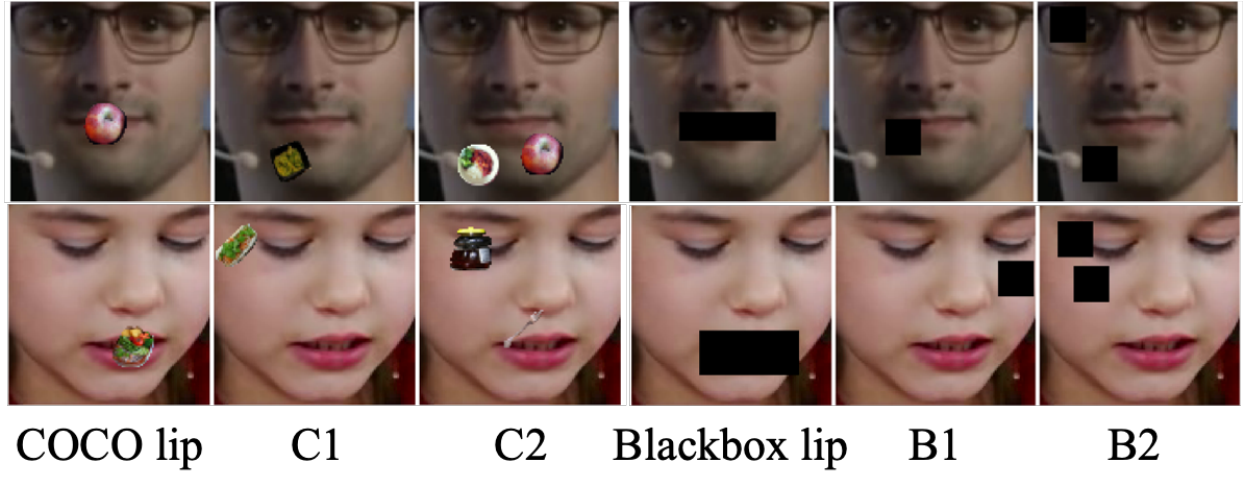}
    \caption{\textbf{Examples of the evaluated occlusions:} COCO lip, C1, C2, black-box lip, B1, and B2.}
    \label{fig:corruption_samples}
\end{figure}

%%%%%%%%%%%%%%%%%%%%%%%%%%%%%%%%%%%%%%%%%%%%%%%%%%%%%%%%%%%%%%%%%%%%%%%%%%%%%%%%%%%%%%%%%%%%%%%%%%%
\noindent\textbf{Lip Occluded Condition.}
To directly assess reliance on mouth motion, we cover the lip region in every frame using either COCO object patches or plain black boxes. COCO patches simulate realistic obstructions, whereas black boxes completely remove visible lip information. Qualitative examples of the two occlusion types are shown in \cref{fig:corruption_samples}. As reported in \cref{tab:lip_masking}, our method remains stable across occlusion types and all evaluation datasets, demonstrating reduced dependence on lip-centric visual cues.

%%%%%%%%%%%%%%%%%%%%%%%%%%%%%%%%%%%%%%%%%%%%%%%%%%%%%%%%%%%%%%%%%%%%%%%%%%%%%%%%%%%%%%%%%%%%%%%%%%%

\noindent\textbf{Random Occluded Condition.}
We further evaluate robustness to spatially unpredictable occlusion by placing one or two COCO patches or black boxes at random facial locations, as illustrated in \cref{fig:corruption_samples}. \Cref{tab:comp_randommask} shows that the advantage of our method is maintained as the number and severity of occlusions increase. Notably, the model also generalizes to COCO object corruptions that are not used by our random masking strategy during training. This suggests that the proposed framework encourages distributed feature utilization rather than memorization of a specific masking pattern.

%%%%%%%%%%%%%%%%%%%%%%%%%%%%%%%%%%%%%%%%%%%%%%%%%%%%%%%%%%%%%%%%%%%%%%%%%%%%%%%%%%%%%%%%%%%%%%%%%%%

\subsection{Ablation Study}

\noindent\textbf{Disentanglement Strategy.} 
\Cref{tab:beta_gamma} examines the effect of varying $\beta$ and $\gamma$. Across the configurations, stronger mutual information between $z_{\mathrm{rel}}$ and $z_{\mathrm{aud}}$ is associated with a smaller performance drop under lip occlusion (Pearson $r=-0.75$). Meanwhile, robustness does not improve monotonically with the overall regularization strength, suggesting that the gains are related to structured cross-modal alignment rather than generic regularization. We estimate the mutual information post hoc using a MINE critic~\cite{belghazi2018mine} on frozen AVA validation features.

\begin{table}[t]
\centering
\small
\setlength{\tabcolsep}{12pt}
\renewcommand{\arraystretch}{0.7}
\small{
\begin{tabular}{cc|c|c|c}
\toprule
$\beta$ & $\gamma$ & $I_1\!\uparrow$ & Clean & Lip drop$\downarrow$ \\
\midrule
0.0 & 0.0 & 0.170 & 93.62 & 5.93 \\
0.3 & 0.7 & 0.212 & 93.76 & 4.63 \\
0.3 & 0.1 & 0.225 & 93.91 & 5.08 \\
0.7 & 0.3 & 0.256 & 93.88 & 4.59 \\
0.5 & 0.5 & 0.258 & 93.92 & 4.69 \\
0.3 & 0.5 & 0.276 & 93.76 & 4.94 \\
0.7 & 0.5 & 0.278 & 93.66 & 4.57 \\
\textbf{0.5} & \textbf{0.1} & \textbf{0.280} & \textbf{93.93} & \textbf{3.49} \\
\bottomrule
\end{tabular}
}
\caption{\textbf{Relationship between $I_1$ and lip-occlusion robustness on AVA.}}
\label{tab:beta_gamma}
\end{table}

\Cref{tab:ablation_l2_l3} evaluates the contributions of $I_2$ and $I_3$. Removing either objective weakens the performance, showing that suppressing audio-related information in $z_{\mathrm{irrel}}$ and separating the two visual subspaces provide complementary constraints.

\begin{figure}[t]
  \centering
  \begin{overpic}[width=0.90\linewidth]{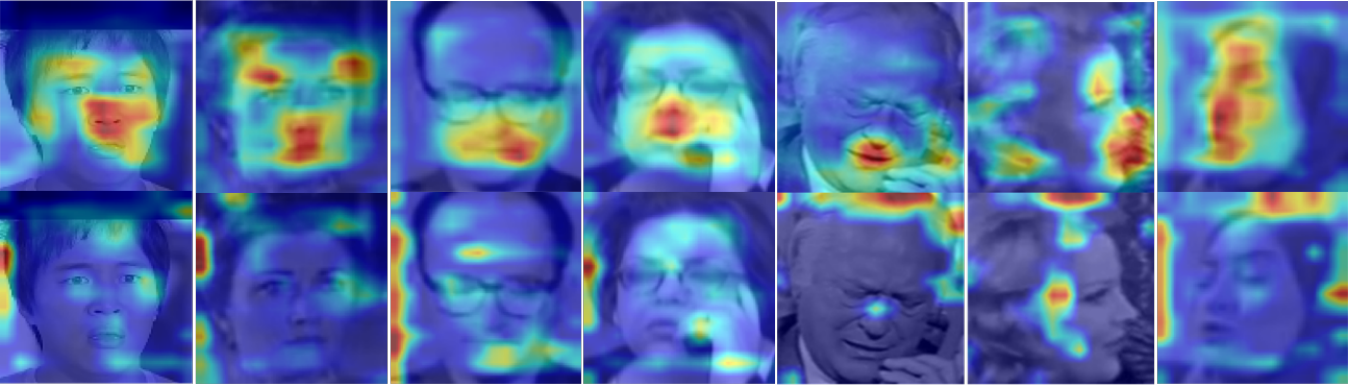}
    \put(-4,20){\rotatebox{90}{\small $z_{\text{rel}}$}}
    \put(-4,5){\rotatebox{90}{\small $z_{\text{irrel}}$}}
  \end{overpic}
  \caption{\textbf{Comparison of speaker-relevant and irrelevant features.}}
  \label{fig:gradcam_irrelevant}
\end{figure}

We further inspect the learned visual factors using Grad-CAM~\cite{selvaraju2017grad}. As shown in ~\cref{fig:gradcam_irrelevant}, $z_{\mathrm{rel}}$ responds to dynamic facial regions related to speaking activity, whereas $z_{\mathrm{irrel}}$ emphasizes static facial areas or background. This separation emerges without explicit spatial or attention supervision.

%%%%%%%%%%%%%%%%%%%%%%%%%%%%%%
\begin{table}[t]
\centering
\label{tab:ablation_l2_l3}
\renewcommand{\arraystretch}{0.7}
\setlength{\tabcolsep}{5pt}
\small{
\begin{tabular}{cc|ccc}
\toprule
${I}_2$ & ${I}_3$ & AVA (mAP) & Columbia (F1 avg) & Talkies (mAP) \\
\midrule
  \ding{55} &   \ding{55} & 93.6 & 82.5 & 88.4 \\
  \ding{51}  & \ding{55}  & 93.7 & 80.0 & 88.9 \\
  \ding{55} &  \ding{51} & 93.8 & 75.5 &  89.0 \\
  \ding{51} &  \ding{51} & \textbf{93.9} & \textbf{85.1} & \textbf{89.2} \\
\bottomrule
\end{tabular}
}
\caption{\textbf{Ablation of the $I_2$ and $I_3$ objectives.}}
\end{table}

\begin{table}[t]
\centering
\label{tab:mask_ib_ablation}
\renewcommand{\arraystretch}{0.7}
\setlength{\tabcolsep}{1pt}
\small{
\begin{tabular}{cc|ccc}
\toprule
IB & Random mask& AVA (mAP)& Columbia (F1 avg)& Talkies (mAP)\\
\midrule
 \ding{55} & \ding{55} & 93.6 & 81.1 & 88.3\\
\ding{55} &  \ding{51} & 93.7 & 83.6 & 88.8 \\
 \ding{51} & \ding{55} & 93.7 & 83.4 & 89.0\\
\ding{51} & \ding{51}& \textbf{93.9} & \textbf{85.1} & \textbf{89.2}\\
\bottomrule
\end{tabular}
}
\caption{\textbf{Ablation of IB and random masking.}}
\end{table}
%%%%%%%%%%%%%%%%%%%%%%%%%%%%%%%

%%%%%%%%%%%%%%%%%%%%%%%%%%%%%%%%%%
\begin{table}[t]
\centering
\label{tab:masking}
\setlength{\tabcolsep}{5pt}
\renewcommand{\arraystretch}{0.7}
\small
\begin{tabular}{l|cc|cc|cc}
\toprule
& \multicolumn{2}{c|}{AVA (mAP)}
& \multicolumn{2}{c|}{Columbia (F1)}
& \multicolumn{2}{c}{Talkies (mAP)} \\
Model 
& Rand. & Lip.
& Rand. & Lip.
& Rand. & Lip. \\
\midrule
Light-ASD
& 88.5 & 88.6
& 62.2 & 80.0
& 74.2 & 85.2 \\

Light-ASD$^{R}$
& 89.5 & 87.5
& \textbf{74.1} & 83.2
& 76.3 & 83.1 \\

\textbf{Ours}
& \textbf{90.0} & \textbf{90.4}
& 73.2 & \textbf{84.0}
& \textbf{77.1} & \textbf{86.6} \\

\bottomrule
\end{tabular}
\caption{\textbf{Effect of random masking$^{R}$ on random and lip occlusion.} Masking alone mainly improves tolerance to random occlusion, whereas our full model remains robust under both random and targeted lip occlusion.}
\end{table}

\Cref{tab:mask_ib_ablation} studies the individual and combined effects of IB and random masking. Both components improve generalization individually, while their combination yields the most consistent performance across datasets. This result supports our design in which IB structures the latent information and masking discourages reliance on localized visual cues.
To distinguish the effect of IB from masking augmentation, we apply the same masking strategy to Light-ASD. As reported in \cref{tab:masking}, masking alone improves tolerance to random occlusion but does not provide the same robustness to targeted lip occlusion. The comparison confirms that IB and random masking serve distinct and complementary roles.

\noindent\textbf{Cross-architecture Generalization.} 
We additionally incorporate the proposed IB objective into TalkNet and LoCoNet. \Cref{tab:talknet} shows consistent improvements under both random and lip occlusion, indicating that the benefit of structured disentanglement is not limited to our lightweight backbone.

\begin{table}[t]
\centering
\small
\setlength{\tabcolsep}{10pt}
\renewcommand{\arraystretch}{0.7}
\label{tab:talknet}
\begin{tabular}{lcc}
\toprule
Method & Rand. & Lip. \\
\midrule
TalkNet (15.7M)
& 85.8 & 80.9 \\
TalkNet + IB
& \textbf{89.6} {\small $(+3.8)$}
& \textbf{88.7} {\small $(+7.8)$} \\
\midrule
LoCoNet (34.3M)
& 73.5 & 86.7 \\
LoCoNet + IB
& \textbf{86.1} {\small $(+12.6)$}
& \textbf{89.5} {\small $(+2.8)$} \\
\bottomrule
\end{tabular}
\caption{\textbf{IB plugged into other architectures (AVA mAP)}.}
\end{table}

%%%%%%%%%%%%%%%%%%%%%%%%%%%%%%%%%%%%%%%%%%%%%%%%%%%%%%%%%%%%%%%%%%%%%%%%%%%%%%%%%%%%%%%%%%%%%%%%%%%

\subsection{Real-World Corruptions}

\begin{table}[th!]
\centering
\label{tab:realworld_corruption}
\setlength{\tabcolsep}{15pt}
\renewcommand{\arraystretch}{0.7}
\small{
\begin{tabular}{l|cc}
\toprule
Model & Motion Blur & Defocus Blur \\
\midrule
TalkNet & 89.1\scriptsize($\downarrow$3.2) & 91.6\scriptsize($\downarrow$0.7) \\
Light-ASD & 89.9\scriptsize($\downarrow$3.7) & 92.8\scriptsize($\downarrow$0.8) \\
\textbf{Ours} & \textbf{91.4\scriptsize($\downarrow$1.5)} & \textbf{93.5\scriptsize($\downarrow$0.4)} \\
\bottomrule
\end{tabular}
}
\caption{\textbf{Robustness to real-world corruptions.}}
\end{table}

We further evaluate robustness beyond synthetic facial occlusion. \Cref{tab:realworld_corruption} reports results under motion and defocus blur, which simulate camera-related visual degradation. Our method remains stable under both conditions, indicating that its robustness is not limited to explicitly masked regions.
\Cref{tab:audio_corruption} evaluates white and babble noise in the audio stream. The model maintains competitive performance under both corruptions, suggesting that the learned representation remains reliable when either modality is degraded.

%%%%%%%%%%%%%%%%%%%%%%%%%%%%%%%%

\subsection{Discussion: Validity of the Audio-as-Proxy}
\begin{table}[th!]
\centering
\label{tab:audio_corruption}
\setlength{\tabcolsep}{1pt}
\renewcommand{\arraystretch}{0.7}
\small{
\begin{tabular}{l|ccccc}
\toprule
 & TalkNet & LoCoNet & Light-ASD & LR-ASD & \textbf{Ours} \\
\midrule
White Noise  & 91.3\scriptsize($\downarrow$1.0) & \textbf{94.5}\scriptsize(\textbf{$\downarrow$0.7}) & 92.6\scriptsize($\downarrow$1.0) & 93.2\scriptsize($\downarrow$0.8) & 93.2\scriptsize(\textbf{$\downarrow$0.7}) \\
Babble Noise & 87.8\scriptsize($\downarrow$4.5) & \textbf{91.6}\scriptsize($\downarrow$3.6) & 89.2\scriptsize($\downarrow$4.4) & 90.5\scriptsize(\textbf{$\downarrow$3.5}) & 90.4\scriptsize(\textbf{$\downarrow$3.5}) \\
\bottomrule
\end{tabular}
}
\caption{\textbf{Robustness to audio corruption.}}

\end{table}

\begin{table}[h!]
\centering
\label{tab:talkinghead_detection}
\renewcommand{\arraystretch}{0.7}
\setlength{\tabcolsep}{15pt}
\small{
\begin{tabular}{l cc}
\toprule
Model & LRS2 (acc) & LRS3 (acc) \\
\midrule
Owens \& Efros & - & 24.8 \\
AVOL-net & - & 58.1 \\
Avobjects & 87.5 & 77.4 \\
Light-ASD & 91.7 & 74.8 \\
\textbf{Ours}      & \textbf{93.8} & \textbf{87.0} \\
\bottomrule
\end{tabular}
}
\caption{\textbf{Talking head detection performance.}}

\end{table}

Since our model uses the audio embedding as a proxy to guide visual disentanglement during training, a natural concern is whether the proxy remains reliable when the audio is noisy, contains off-screen speech, or is inconsistent with visible facial motion. For noisy audio, \cref{tab:audio_corruption} shows no disproportionate drop relative to baselines. Although $z_{\mathrm{aud}}$ remains an input to the ASD classifier at inference, its role as a proxy for the IB regularizer is restricted to training. For off-screen speech, the frame-level $\mathcal{L}_{\mathrm{cls}}$ supervision on the visible face encourages $z_{\mathrm{aud}}$ to emphasize visible-speaker activity rather than generic voice presence. Our strong performance on WASD (\cref{tab:columbia_original}), a benchmark with frequent overlapping and off-screen speech, provides empirical evidence that the resulting representation remains effective under such conditions. When visible facial motion occurs without active speech, the frame-level label $Y=0$ discourages the model from treating lip motion as sufficient evidence of speaking.

%%%%%%%%%%%%%%%%%%%%%%%%%%%%%%%%%%%%%%%%%%%%%%%%%%%%%%%%%%%%%%%%%%%%%%%%%%%%%%%%%%%%%%%%%%%%%%%%%%%

\subsection{Application: Talking Head Detection}
To assess the transferability of our representations beyond ASD, we evaluate on the downstream task of talking head detection, which aims to identify and track the currently speaking face. Following prior work~\cite{afouras2020self,arandjelovic2018objects,owens2018audio}, we use LRS2~\cite{afouras2018deep} and LRS3~\cite{afouras2018lrs3}, which contain multi-speaker broadcast and debate footage. As shown in \cref{tab:talkinghead_detection}, our model achieves the best accuracy on both LRS2 and LRS3.

\section{Conclusion}
\label{conclusion}
We propose an information-theoretic framework for active speaker detection that disentangles visual features into speaker-relevant and irrelevant components. By introducing mutual information objectives tailored to the multi-modal nature of ASD, our method learns compact, invariant representations without extra supervision. Combined with random masking to reduce lip-centric shortcuts, it mitigates shortcut bias and improves robustness to occlusion and blur, offering a principled approach to reliable audio-visual systems.

\section*{Acknowledgments}
This work was supported in part by the National Research Foundation of Korea(NRF) grant funded by the Korea government(MSIT) (RS-2025-02217071), and in part by the Institute of Information \& communications Technology Planning \& Evaluation (IITP) grant funded by the Korea government(MSIT) (RS-2021-II211341, RS-2025-25422680).

\bibliography{aaai2027}

\clearpage

\setcounter{page}{1}
 \setcounter{equation}{0}
 \renewcommand{\theequation}{A.\arabic{equation}}
 \setcounter{figure}{0}
 \renewcommand{\thefigure}{A.\arabic{figure}}
 \setcounter{table}{0}
 \renewcommand{\thetable}{A.\arabic{table}}
  \setcounter{section}{0}
\renewcommand{\thesection}{A.\arabic{section}}

\section{Implementation Details}
Experiments were conducted using NVIDIA GeForce RTX 3090 GPUs (24 GB) and 128 GB system RAM, running Ubuntu 20.04, PyTorch 1.10, and CUDA 11.1. We use a fixed random seed of 42 for all experiments, including model initialization, data shuffling, and random masking. Following the standard evaluation protocols of each dataset, we report mAP on AVA, Talkies, and WASD and average F1-score on Columbia. These metrics follow the established evaluation protocols of the respective benchmarks, enabling direct comparison with prior ASD methods. All reported results are obtained from a single training run. 

\section{Grad-CAM Visualization to validate Structured Information Disentanglement}
\begin{figure}[h!]
    \begin{minipage}[t]{\linewidth}
  \centering
  \includegraphics[width=1.0\linewidth]{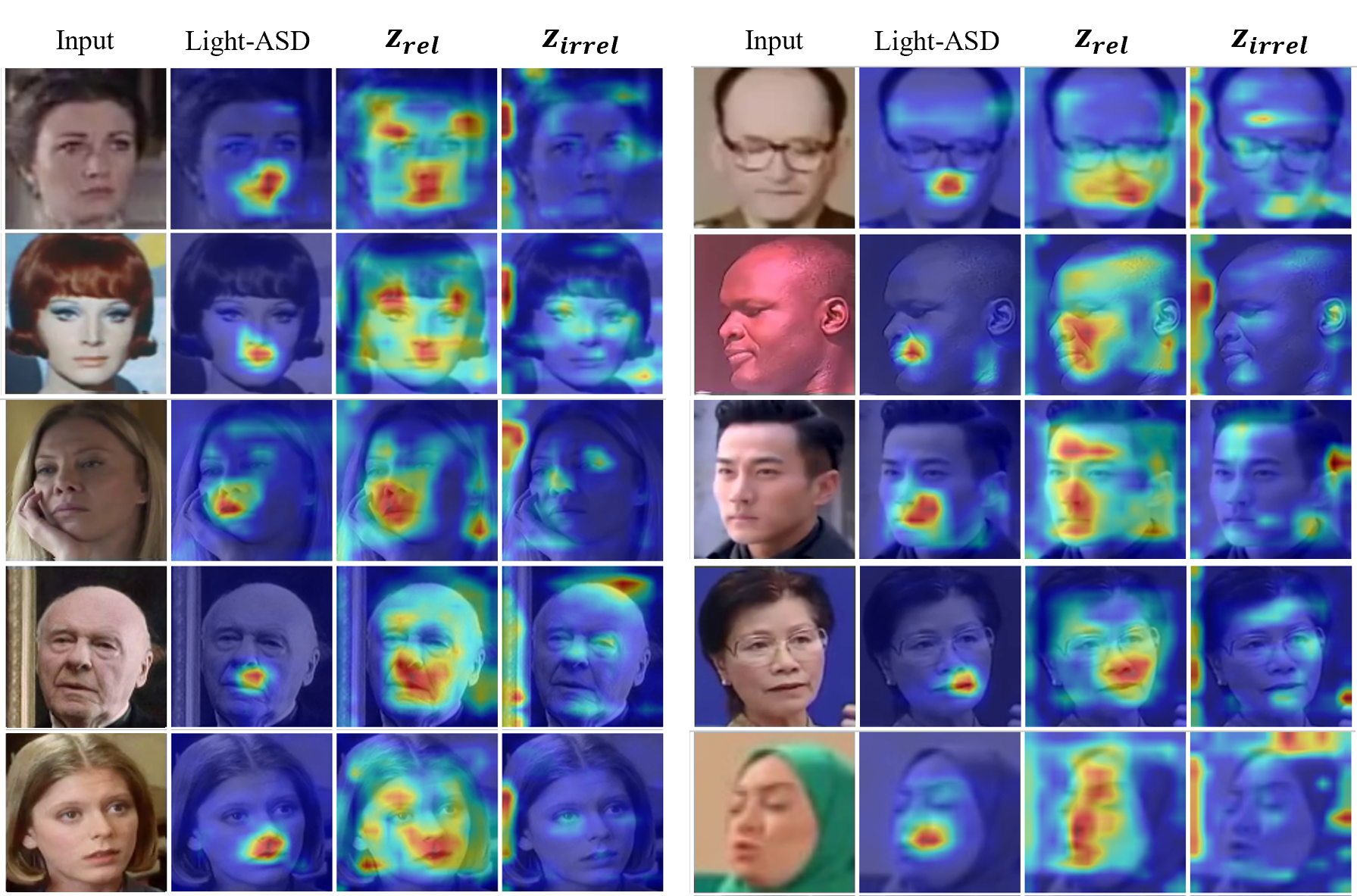}
      \end{minipage}
  \caption{\textbf{Comparison of relevant features.} We compare the Grad-CAM visualizations of Light-ASD and our model. Light-ASD focuses heavily on the mouth region, whereas our $z_{rel}$ distributes attention more broadly across the face and $z_{irrel}$ attends to background areas.}
  \label{fig:gradcam_relevant}
\end{figure}

Fig.\ref{fig:gradcam_relevant} visualizes the difference of Light-ASD~\cite{liao2023light} and our model. Light-ASD~\cite{liao2023light} focuses mainly on the mouth, whereas our model distributes attention across broader facial regions, including eyes, head motion, and temporal cues. This highlights the effectiveness of our disentanglement and random masking strategy in learning generalizable and robust speaker representations.

\begin{figure}[t!]
    \begin{minipage}[t]{\linewidth}
  \centering
  \includegraphics[width=1.0\linewidth]{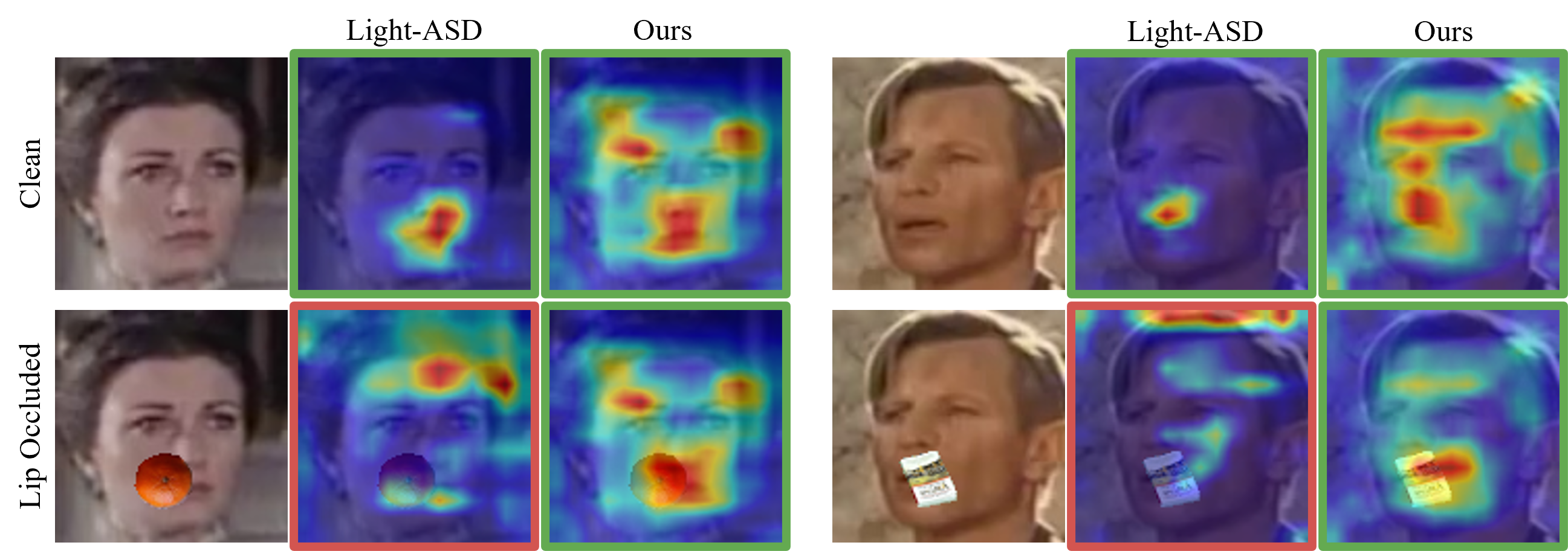}
      \end{minipage}
  \caption{\textbf{Comparison on clean and lip-occluded frames.} Each row corresponds to a different condition (Clean / Lip Occluded), and each column pair shows the Grad-CAM of the baseline and our method for two different subjects. While both methods attend to the lip region under clean conditions, the baseline fails under occlusion by shifting focus to irrelevant regions (e.g., forehead, background), whereas our method consistently maintains attention on speech-relevant facial regions.}
  \label{fig:gradcam_occ}
\end{figure}

Fig.\ref{fig:gradcam_occ} illustrates the GradCAM visualizations comparing the Light-ASD~\cite{liao2023light} and our method under clean and lip-occluded conditions. Under clean frames, both methods produce reasonable attention maps focused on the lip region. However, a key distinction emerges: while the ~\cite{liao2023light} concentrates its attention narrowly on the lips, our method attends to a broader facial region that encompasses the lips and surrounding areas relevant to speech activity. This difference becomes critical in the lip-occluded scenario. When the lip region is blocked, the baseline loses its primary cue and shifts attention to irrelevant regions such as the forehead or background, leading to incorrect predictions. In contrast, our method maintains meaningful attention on dynamic facial regions beyond the lips, demonstrating robustness to occlusion. This behavior highlights the advantage of our disentangled feature representation, which prevents over-reliance on a single facial cue.

\section{Lip- and Random-Occlusion Implementation Details}

We evaluate model robustness under two categories of occlusion: lip  occlusion and random occlusion. All occlusions are applied at the frame level during inference only, with no modifications to model training. 
For lip occlusion, the mouth region is localized in every frame using dlib's 68-point facial landmark detector~\cite{dlib, dlib68}, specifically landmarks 48--67. A tight bounding box is computed over these landmarks, and the region is covered by one of two mask types: a randomly sampled COCO object image~\cite{coco} resized to fit the bounding box, following the object occlusion protocol of~\cite{voo2022delving, cav2vec}, or a plain black rectangle that completely removes all lip pixel information. The former simulates realistic occlusions such as hands, accessories, or other objects obstructing the lower face, while the latter tests robustness under total signal absence. Note that this occlusion pipeline is contingent on successful facial landmark detection; in frames where the face is heavily occluded, out of view, or at an extreme pose, dlib may fail to detect reliable landmarks, in which case no mask is applied to that frame.

For random occlusion, patches are randomly positioned within the face bounding box across the entire face crop rather than targeting the lip region specifically. We consider four occlusion levels: one COCO patch (C1), two COCO patches (C2), one blackbox patch (B1), and two blackbox patches (B2). COCO patches are sampled uniformly from the COCO validation set~\cite{coco} and resized to a fixed proportion of the face crop, while blackbox patches are filled with zeros. 

\begin{table*}[t]
\centering
\caption{\textbf{Performance under lip-occluded conditions.} Columbia F1-scores for each model under lip-masked settings are reported. Our method outperforms all baselines with minimal degradation.}
\label{tab:sup_lip_masking}
\vspace{-3mm}
\small
\setlength{\tabcolsep}{4pt}
\begin{tabular}{l|>{\centering\arraybackslash}p{0.6cm}>{\centering\arraybackslash}p{0.6cm}>{\centering\arraybackslash}p{0.6cm}>{\centering\arraybackslash}p{0.6cm}>{\centering\arraybackslash}p{0.6cm}|>{\centering\arraybackslash}p{0.6cm}|>{\centering\arraybackslash}p{0.6cm}>{\centering\arraybackslash}p{0.6cm}>{\centering\arraybackslash}p{0.6cm}>{\centering\arraybackslash}p{0.6cm}>{\centering\arraybackslash}p{0.6cm}|>{\centering\arraybackslash}p{0.6cm}}
\toprule
& \multicolumn{6}{c|}{\textbf{COCO Lip Occlusion }} & \multicolumn{6}{c}{\textbf{Blackbox Lip Occlusion }} \\
\textbf{Model} & bell & boll & lieb & long & sick & avg & bell & boll & lieb & long & sick & avg \\
\midrule
TalkNet   & 19.8 & 39.3 & 27.7 & 8.4  & 39.6 & 27.0 & 35.1 & 69.6 & 49.0 & 14.9 & 70.1 & 47.8 \\
LoCoNet   & 77.1 & 49.7 & 48.7 & 57.2 & 53.2 & 57.2 & 29.3 & 28.3 & 57.7 & 39.9 & 31.3 & 37.3 \\
TalkNCE   & 68.6 & 56.2 & 52.9 & 60.6 & 52.0 & 58.1 & 77.1 & 49.7 & 48.7 & 57.2 & 53.2 & 57.6 \\
Light-ASD & 84.4 & 67.4 & 79.0 & 66.0 & 80.7 & 75.5 & 81.5 & \textbf{78.2} & 81.1 & 74.4 & 85.1 & 80.0 \\
LR-ASD    & \textbf{84.7} & 68.7 & 85.0 & \textbf{83.1} & 78.2 & 79.9 & 86.9 & 73.2  & 82.5 & \textbf{85.3}& 80.6 & 81.7 \\
\textbf{Ours}      & 84.5 & \textbf{73.1} & \textbf{87.1} & 79.5 & \textbf{85.6} & \textbf{82.6} & \textbf{87.8} & 77.9 & \textbf{85.0} & 82.6 & \textbf{86.8} & \textbf{84.0} \\
\bottomrule
\end{tabular}
\end{table*}

\begin{table*}[th!]
\centering
\caption{\textbf{Columbia F1-score under random occlusion conditions.} We report per-subject performance across increasing levels of random occlusion. C1 and C2 denote 1 and 2 COCO image patches, while B1 and B2 denote 1 and 2 random black boxes overlaid on input frames.}
\label{tab:columbia_random_masking}
\resizebox{\textwidth}{!}{%
\renewcommand{\arraystretch}{1.1}
\setlength{\tabcolsep}{5pt}
\begin{tabular}{ll|ccccc|c||ll|ccccc|c}
\toprule
\textbf{Model} & & \textbf{bell} & \textbf{boll} & \textbf{lieb} & \textbf{long} & \textbf{sick} & \textbf{avg} &
\textbf{Model} & & \textbf{bell} & \textbf{boll} & \textbf{lieb} & \textbf{long} & \textbf{sick} & \textbf{avg} \\
\midrule
\multirow{4}{*}{\textbf{TalkNet}}
& C1 & 42.7 & 60.9 & 62.8 & 34.6 & 54.2 & 51.0 & \multirow{4}{*}{\textbf{LoCoNet}}
& C1 & 74.1 & 62.0 & 59.7 & 64.5 & 65.9 & 65.2 \\
& C2 & 41.4 & 61.9 & 45.0 & 32.5 & 56.0 & 47.3 & & C2 & 72.5 & 60.7 & 58.4 & 63.1 & 64.5 & 63.8 \\
& B1 & 40.2 & 59.0 & 55.8 & 39.5 & 57.5 & 50.4 & & B1 & 54.0 & 45.2 & 43.5 & 47.0 & 48.0 & 47.5 \\
& B2 & 25.0 & 33.0 & 35.5 & 24.8 & 41.2 & 31.9 & & B2 & 43.7 & 36.6 & 35.2 & 38.0 & 38.8 & 38.4 \\
\midrule
\multirow{4}{*}{\textbf{TalkNCE}}
& C1 & 74.1 & 62.1 & 59.7 & 64.5 & 65.9 & 65.2 & \multirow{4}{*}{\textbf{Light-ASD}}
& C1 & 82.1 & 73.6 & 79.3 & 76.9 & 83.1 & 79.0 \\
& C2 & 73.0 & 61.1 & 58.8 & 63.5 & 64.9 & 64.2 & & C2 & 77.6 & 74.4 & 71.8 & 85.1 & 77.6 & 77.3 \\
& B1 & 66.5 & 55.7 & 53.6 & 57.9 & 59.1 & 58.5 & & B1 & 53.9 & 47.8 & 76.6 & 66.5 & 66.0 & 62.2 \\
& B2 & 54.0 & 45.2 & 43.5 & 47.0 & 48.0 & 47.5 & & B2 & 10.6 & 20.8 & 35.9 & 27.6 & 45.2 & 28.0 \\
\midrule
\multirow{4}{*}{\textbf{LR-ASD}}
& C1 & \textbf{85.2} & 71.0 & 85.9 & 83.3 & 70.4 & 79.2 & \multirow{4}{*}{\textbf{Ours}}
& C1 & 82.2 & \textbf{77.0} & \textbf{89.4} & \textbf{84.8} & \textbf{84.3} & \textbf{83.7} \\
& C2 & \textbf{80.4} & 71.9 & 82.9 & 83.3 & 75.7 & 78.8 & & C2 & 77.5 & \textbf{80.4} & \textbf{85.8} & \textbf{85.5} & \textbf{82.3} & \textbf{82.3} \\
& B1 & 54.8 & 54.1 & \textbf{81.0} & \textbf{75.4} & \textbf{75.9} & 68.1 & & B1 & \textbf{77.4} & \textbf{60.4} & 80.6 & 74.8 & 73.1 & \textbf{73.2} \\
& B2 & 48.6 & \textbf{53.8} & \textbf{70.7} & \textbf{69.0} & \textbf{69.7} & 62.4 & & B2 & \textbf{73.5} & 50.8 & 68.0 & 66.2 & 58.2 & \textbf{63.3} \\
\bottomrule
\end{tabular}
}
\end{table*}

\section{Lip-occluded Evaluation per person (Columbia Dataset)}
To further assess the robustness of each model under partial occlusion, we simulate lip-masked conditions using two types of masks: a COCO-based patch, which overlays a realistic object image on the lip region, and a blackbox mask, which completely removes the lip signal with a solid black rectangle. Table~\ref{tab:sup_lip_masking} presents the per-subject F1-scores on the Columbia dataset under both settings, extending the average-only results reported in the original papers.

Under COCO patch occlusion, TalkNet~\cite{tao2021someone} shows a severe performance collapse, as the complex texture overlay strongly disrupts lip feature extraction. LoCoNet~\cite{wang2024loconet} and TalkNCE~\cite{talknce} achieve moderate robustness, while Light-ASD~\cite{liao2023light} and LR-ASD~\cite{liao2025lr} maintain relatively higher scores. Our method achieves the best average with consistently strong per-subject scores across all five speakers.

Under blackbox occlusion, a different trend emerges: LR-ASD~\cite{liao2025lr} degrades substantially, suggesting that its robustness to COCO patches does not generalize to complete signal removal. LoCoNet~\cite{wang2024loconet} similarly suffers under this setting. In contrast, our method maintains the highest average with minimal degradation across both occlusion types.

\section{Random-occluded Evaluation per person (Columbia Dataset)}
To further examine model robustness under non-lip-targeted occlusion, we evaluate each model under randomly placed patches of increasing intensity. Table~\ref{tab:columbia_random_masking} reports per-subject F1-scores under four conditions: one and two COCO image patches (C1, C2) and one and two blackbox patches (B1, B2) placed randomly across the face.

Under COCO patch occlusion, most models maintain relatively stable performance at C1 but degrade noticeably at C2, with TalkNet~\cite{tao2021someone} showing the sharpest decline. LR-ASD~\cite{liao2025lr} and our method remain competitive across both C1 and C2, suggesting greater tolerance to texture-based distractors. Under blackbox occlusion, the degradation is more severe across all baselines. Light-ASD~\cite{liao2023light} and TalkNCE~\cite{talknce} drop substantially from B1 to B2, while LoCoNet~\cite{wang2024loconet} struggles consistently across both blackbox conditions. Our method achieves the highest average at every occlusion level and exhibits the most gradual degradation from C1 to B2.

% ===========
\begin{table}[t]
\centering
\caption{\textbf{Summary of methods using pre-training and their datasets.} While prior works rely on pre-trained visual and/or audio features (e.g., ImageNet~\cite{deng2009imagenet}, AudioSet~\cite{gemmeke2017audio}), our model is trained from scratch.}
\small
\resizebox{\columnwidth}{!}{%
\setlength{\tabcolsep}{7pt} 
\begin{tabular}{l|c|c}
\toprule
\textbf{Method} & \textbf{Visual} & \textbf{Audio} \\
\midrule
ASC~\cite{alcazar2020active}     & ImageNet & - \\
MAAS~\cite{alcazar2021maas}      & ImageNet & - \\
UniCon~\cite{zhang2021unicon}    & ImageNet & - \\
ASDNet~\cite{kopuklu2021design}  & ImageNet & - \\
EASEE-50~\cite{alcazar2022end}   & ImageNet & - \\
SPELL~\cite{min2022learning}     & ImageNet & - \\
SPELL+~\cite{min2022learning}    & ImageNet & - \\
LoCoNet~\cite{wang2024loconet}   & ImageNet & AudioSet \\
TalkNCE~\cite{talknce}   & ImageNet & AudioSet \\
\textbf{Ours}                             & - & - \\
\bottomrule
\end{tabular}
}
\label{tab:pretraining_summary}
\end{table}
% ===========

\section{Comparison of Pre-training Strategies in ASD Models}

Several recent ASD methods adopt a pre-training strategy for their backbone networks.
As summarized in Table~\ref{tab:pretraining_summary}, most approaches utilize the ImageNet~\cite{deng2009imagenet} dataset for visual feature pre-training, following standard practice in computer vision.
For audio pre-training, LoCoNet~\cite{wang2024loconet}, TalkNCE~\cite{talknce} additionally employs AudioSet~\cite{gemmeke2017audio} for the audio encoder.
After pre-training, all models are fine-tuned or trained for the ASD task exclusively on ASD benchmark datasets (e.g., AVA-ActiveSpeaker~\cite{roth2020ava}, Talkies~\cite{alcazar2021maas}), without using additional external datasets for target task training.
The pre-trained weights serve only as initialization, and do not involve further training on non-ASD data for the final downstream task.

Unlike most existing approaches, our model does not require any pre-training on large-scale external datasets such as ImageNet~\cite{deng2009imagenet} or AudioSet~\cite{gemmeke2017audio}. Nevertheless, it achieves competitive or even superior performance compared to pre-trained counterparts.
Furthermore, our architecture is highly lightweight, which facilitates efficient training and inference.

% \begin{figure}[t]
%     \centering
%     \includegraphics[width=0.7\linewidth]{AnonymousSubmission/LaTeX/fig/surface.png}
%     \caption{Normalized surface plot showing the average of normalized AVA mAP and Columbia F1 scores across different $\beta$ and $\gamma$ values. Brighter regions indicate better overall performance.}
%     \label{fig:avg_surface}
% \end{figure}

\begin{figure*}[th]
    \centering
    \includegraphics[width=0.9\linewidth]{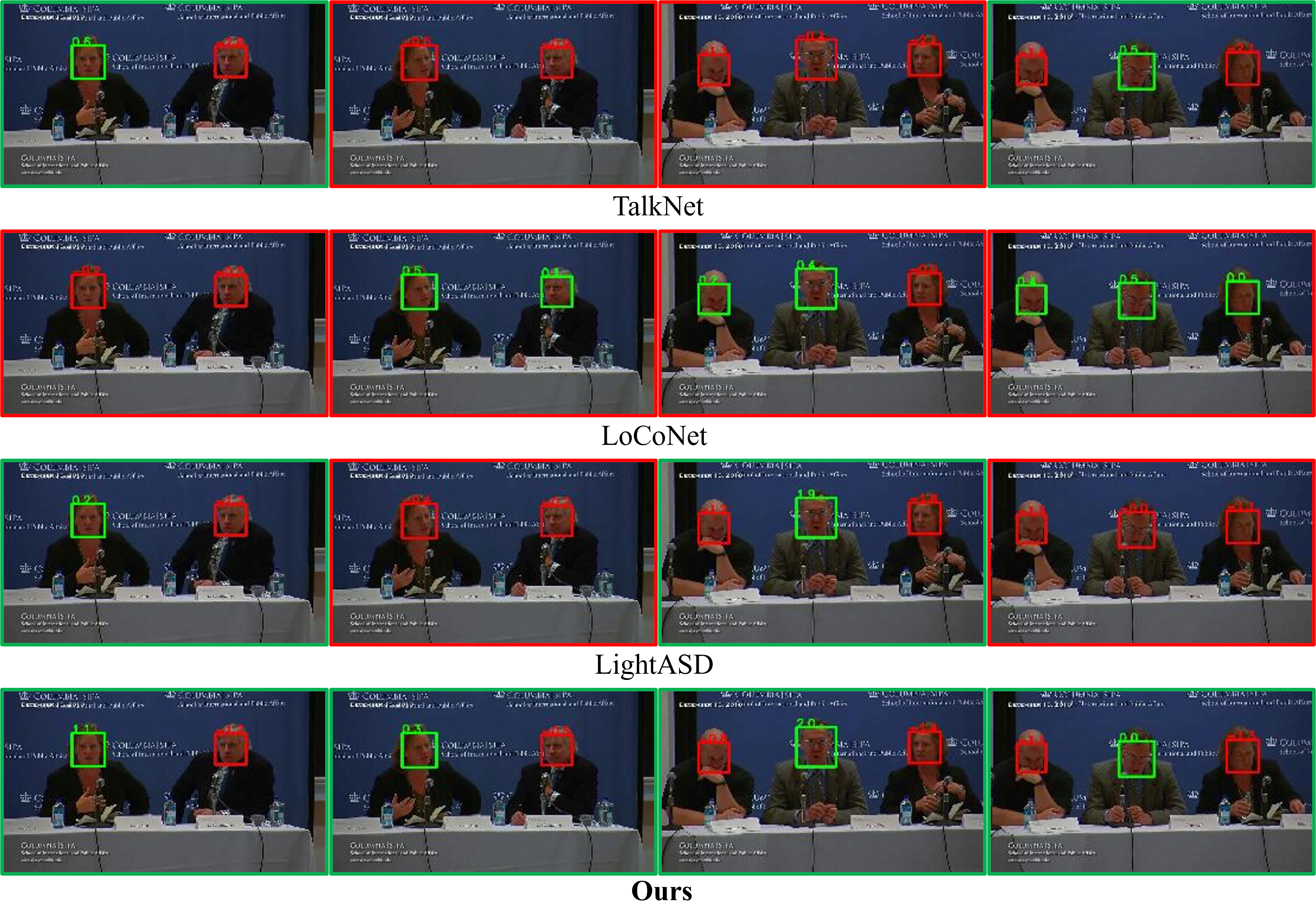}
    \caption{\textbf{Qualitative comparison of active speaker detection on the Columbia dataset.} Each row corresponds to a different model: TalkNet, LoCoNet, Light-ASD, and Ours (from top to bottom). Our method provides most accurate and robust predictions, especially in challenging settings involving camera motion or the presence of multiple people in the scene.}
    \label{fig:suppl_asd}
\end{figure*}

\section{Qualitative Results of Active Speaker Detection}
To evaluate the generalization capability of our model on cross-domain scenarios, we present qualitative results on the Columbia dataset in Fig.\ref{fig:suppl_asd}. The figure compares four models: TalkNet, LoCoNet, Light-ASD, and our method. In each frame, correctly predicted active speakers are highlighted with \textcolor{green}{green boxes}, while incorrect predictions are marked with \textcolor{red}{red boxes}. The colored border around each frame indicates whether the overall frame-level prediction is correct (\textcolor{green}{green} border) or incorrect (\textcolor{red}{red} border). Our method demonstrates more robust detection, particularly under challenging conditions such as occlusion or domain shift. \textit{Please refer to the supplementary videos in the ``ASD Columbia demo videos'' directory for a complete visual comparison.}

\begin{figure*}
    \centering
    \includegraphics[width=1.0\linewidth]{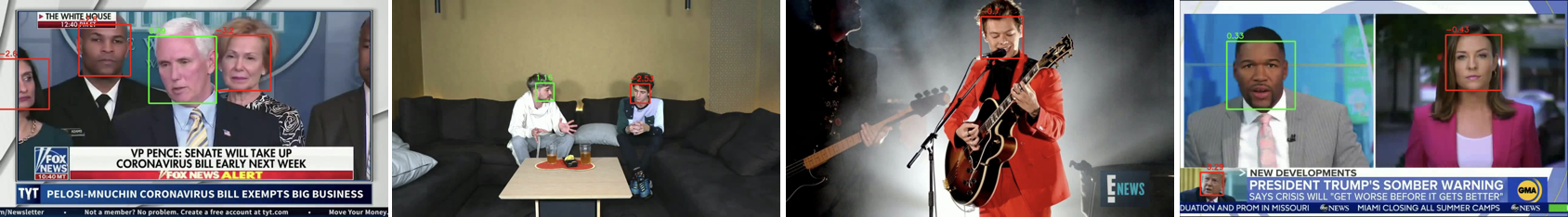}
    \caption{\textbf{Speaker Detection Results on the Talkies dataset.} The model demonstrates strong robustness under diverse real-world conditions presented in the Talkies dataset. Despite challenges such as microphones covering the mouth region, off-axis talking, or performers being surrounded by dynamic visual elements, the model consistently identifies the correct active speaker by effectively leveraging both audio cues and visual motion patterns.
}
\label{fig:talkies}
\end{figure*}

\begin{figure*}
    \centering
    \includegraphics[width=1.0\linewidth]{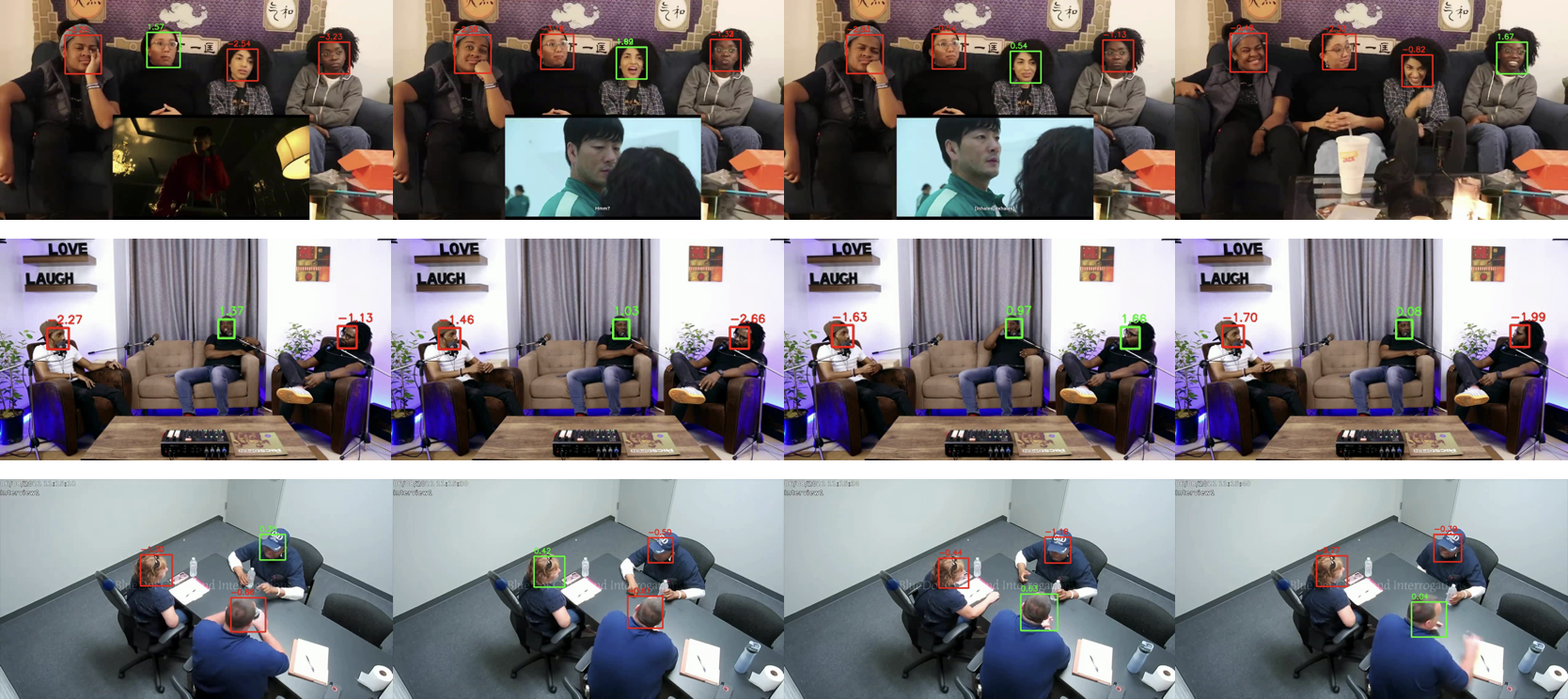}
    \caption{\textbf{Speaker Detection Results on the WASD dataset.} The WASD dataset contains complex multi-person interactions, overlapping speech, and a variety of camera viewpoints ranging from frontal indoor conversations to top-down interview settings. Across these scenarios, the model reliably associates speech segments with the correct individual even when faces are partially hidden, turned away from the camera, or closely overlapping with others.
}
    \label{fig:wasd}
\end{figure*}

\noindent\textbf{Additional Real-World Results (Talkies and WASD).}
Figures~\ref{fig:talkies} and~\ref{fig:wasd} present qualitative results on the Talkies and WASD datasets, which feature challenging real-world conditions such as microphone occlusion, side-view talking, rapid head movements and offscreen scenarios. Across these scenarios, our model reliably identifies the active speaker, even when the mouth region is partially hidden or facial cues are degraded. \textit{Please refer to the supplementary videos in the ``ASD Real world demo videos'' directory for a complete visual comparison.}

\begin{figure*}[t!]
    \centering
    \includegraphics[width=0.9\linewidth]{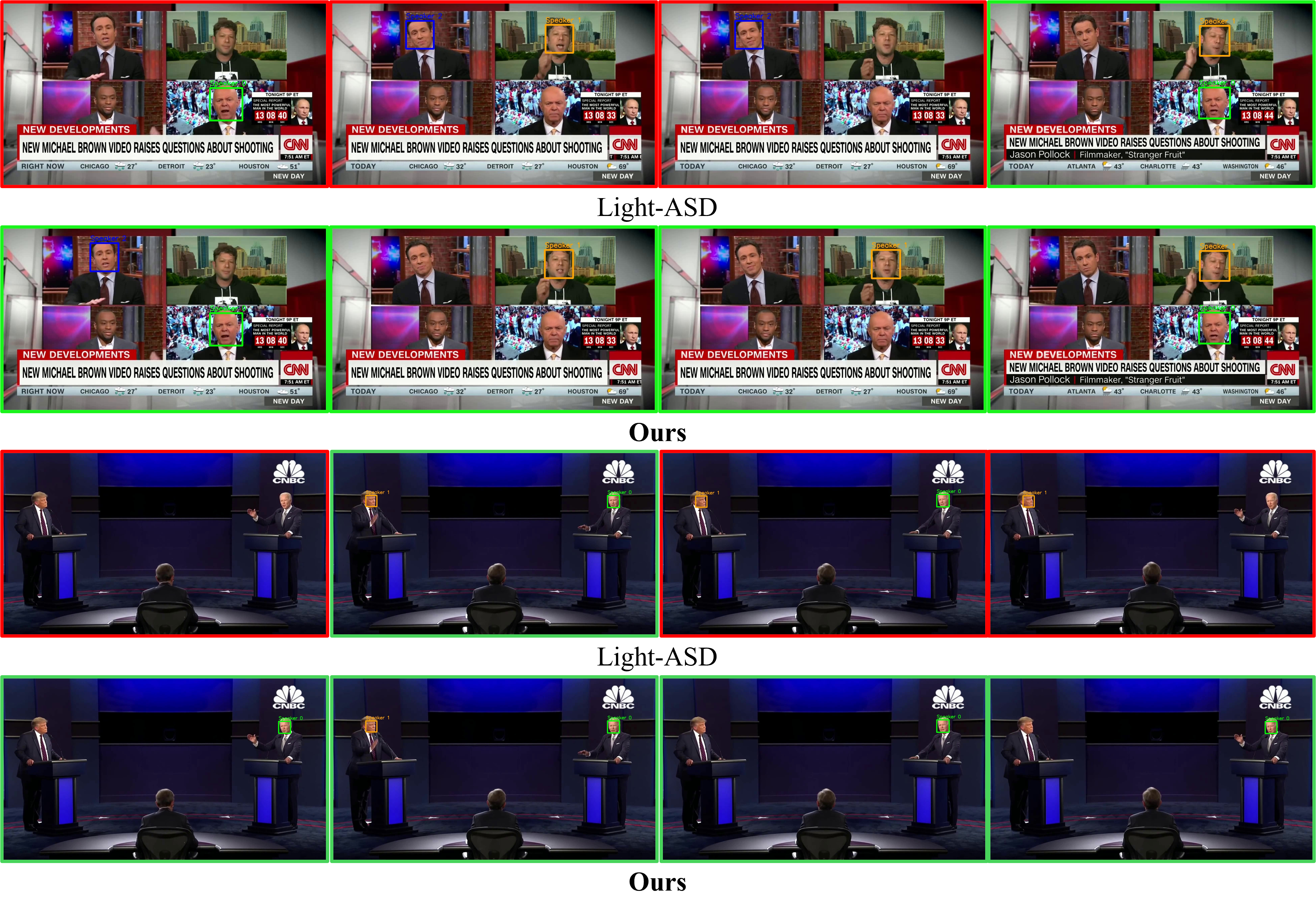}
    \vspace{-3mm}
    \caption{\textbf{Qualitative comparison of talking head detection results.} Our model (bottom rows) shows improved accuracy and stable speaker tracking over Light-ASD (top rows), especially in occluded and multi-speaker scenes.}
    \label{fig:suppl_thd}
\end{figure*}

\section{Additional Qualitative Results of Talking Head Detection}

To further evaluate our model's ability to support downstream tasks, we present additional qualitative results on the talking head detection task across two video samples (Fig.\ref{fig:suppl_thd}). Each row provides a frame-level comparison between Light-ASD and our model. The border color of each frame indicates the correctness of the prediction (\textcolor{green}{green} for correct, \textcolor{red}{red} for incorrect). Within each frame, speaker tracking is visualized using uniquely colored bounding boxes, where each color corresponds to a different speaker identity. Our model (bottom row) consistently achieves more accurate frame-level predictions and more stable speaker tracking than Light-ASD (top row), especially in challenging conditions such as overlapping speech and occlusions. \textit{Please refer to the supplementary videos in the ``TalkingHeadDetection demo videos" directory.}

\begin{figure*}[t!]
    \centering
    \includegraphics[width=0.9\linewidth]{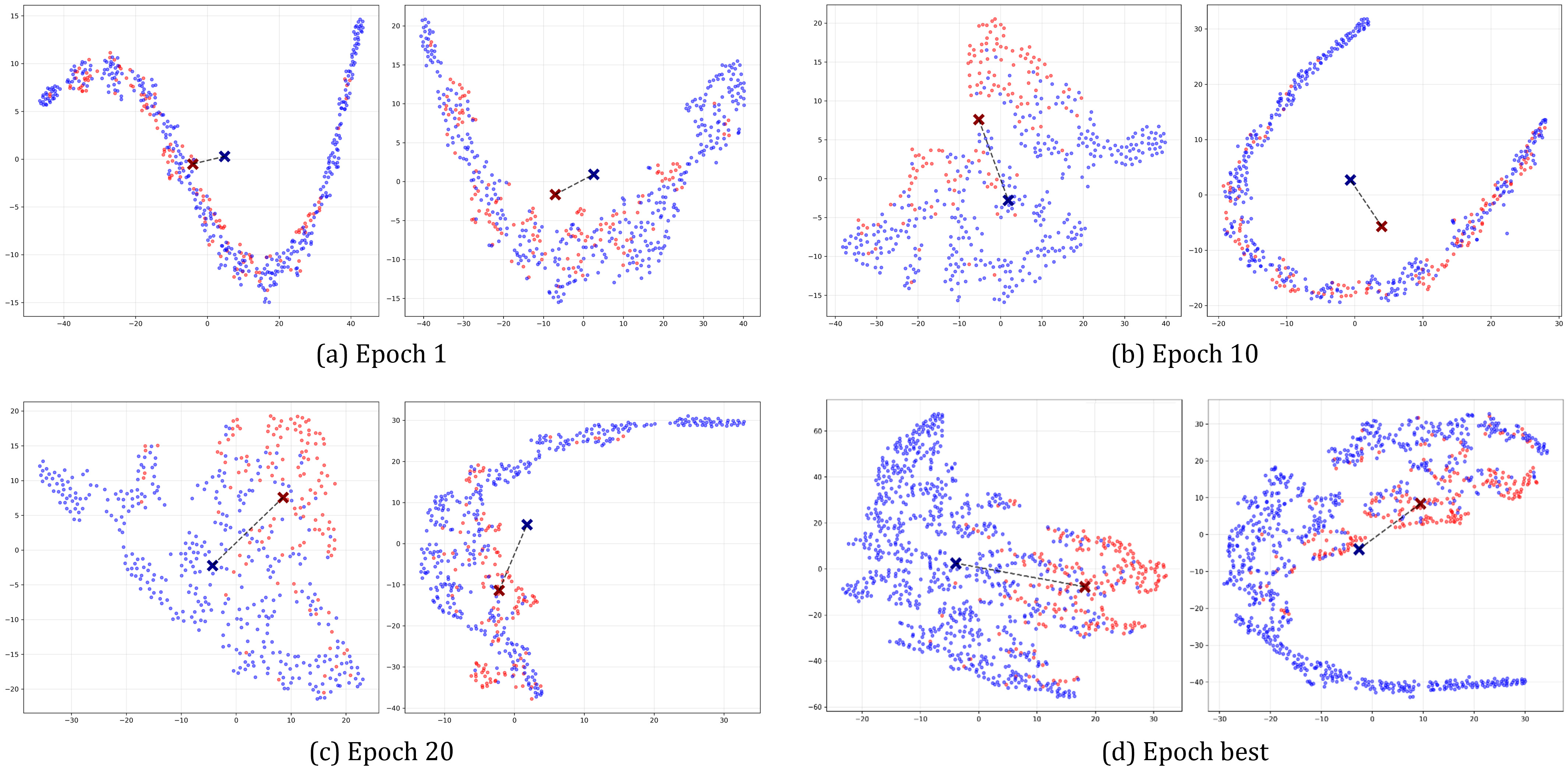}
    \caption{\textbf{Progression of latent space disentanglement over training.}
    t-SNE visualizations of $z_{\text{rel}}$ (left) and $z_{\text{irrel}}$ (right) across training epochs (1, 10, 20, best). 
    Red and blue dots indicate speaking and non-speaking instances, respectively, with their cluster centers denoted as ×.
    As training progresses, $z_{\text{rel}}$ shows increasing inter-class separation, while $z_{\text{irrel}}$ maintains overlapping distributions, validating the effectiveness of our disentanglement objective.}
    \label{fig:suppl_tsne}
\end{figure*}

\section{t-SNE Visualization across Training Epochs}

To further analyze the disentanglement process, we visualize the latent embeddings $z_{\text{rel}}$ and $z_{\text{irrel}}$ over several training epochs using t-SNE. Fig.\ref{fig:suppl_tsne} presents snapshots at Epoch 1, 10, 20, and the best-performing epoch. As training proceeds, the speaker-relevant representation $z_{\text{rel}}$ becomes increasingly structured, showing clear separation between speaking and non-speaking instances. The distance between the cluster centers grows, reflecting improved class discrimination. In contrast, $z_{\text{irrel}}$ consistently displays entangled clusters throughout the epochs, suggesting it captures visual information orthogonal to speaker identity.

Notably, at the best epoch, the difference between the inter-class center distances of $z_{\text{rel}}$ and $z_{\text{irrel}}$ becomes the most pronounced. This confirms that speaker-relevant and irrelevant information are effectively disentangled, as $z_{\text{rel}}$ emphasizes class separation while $z_{\text{irrel}}$ remains invariant to speaker activity.

\end{document}